\documentclass{article}
\usepackage{iclr2027_conference,times}

\usepackage{amsmath,amsfonts,bm}

\def\eqref#1{equation~\ref{#1}}

\def\1{\bm{1}}

\DeclareMathAlphabet{\mathsfit}{\encodingdefault}{\sfdefault}{m}{sl}
\SetMathAlphabet{\mathsfit}{bold}{\encodingdefault}{\sfdefault}{bx}{n}

\usepackage{hyperref}
\usepackage{url}
\usepackage{graphicx}
\usepackage{booktabs}
\usepackage{tabularx}
\usepackage{multirow}
\usepackage{amsmath,amssymb}
\usepackage{amsthm}
\usepackage{xspace}
\usepackage{xcolor}
\usepackage{listings}
\usepackage{float}
\usepackage{subcaption}
\usepackage{placeins}
\usepackage[inline]{enumitem}
\usepackage{fontawesome5}
\usepackage{hyperref}

\newcommand{\theTool}[0]{\textsc{ProtoGuard}\xspace}
\newcommand{\nuScr}[0]{$\nu$\textsc{Scr}\xspace}

\newcommand{\configprefix}{C}
\DeclareRobustCommand{\config}[1]{\configprefix#1}
\newcommand{\configlegenditem}[3]{%
  {\color[HTML]{#2}\rule{1.4ex}{0.8ex}}~\gcstart\config{#1}:\gcend{} #3}
\newcommand{\configlegend}{%
  \par\smallskip
  {\scriptsize
  \configlegenditem{1}{737373}{No protocol}\quad
  \configlegenditem{2}{0072B2}{Global protocol}\quad
  \configlegenditem{3}{AA4499}{Local projection}\quad
  \configlegenditem{4}{D55E00}{+ Enforcement}\quad
  \configlegenditem{5}{009E73}{+ Scheduling}\par}}
\newcommand{\configplot}[1]{%
  \includegraphics[width=\linewidth]{#1}%
  \configlegend}

\title{\theTool:  Safe and Token-Efficient LLM Agent Interaction through Formal Protocols}

\author{
\begin{tabular}{@{}l@{}}
\textbf{Tzu-Chun Chen}$^{1,*,\dagger}$,
\textbf{Sibtain Hamayun}$^{1}$,
\textbf{Ping Hou}$^{2,*,\dagger}$, \\
\textbf{Yang Li}$^{2}$,
\textbf{Trang Thi Nguyen}$^{1,*}$,
\textbf{Nobuko Yoshida}$^{2}$
\end{tabular} 
\\[.7em]
$^{1}$ Microsoft Frontier Co. \\
$^{2}$ Department of Computer Science, University of Oxford \\[0.5em]
\small\texttt{\{tzuchunchen,Muhammad.Hamayun,Trang.Nguyen\}@microsoft.com} \\
\small\texttt{\{ping.hou,nobuko.yoshida\}@cs.ox.ac.uk}, 
\small\texttt{yang.li@wolfson.ox.ac.uk}
\\[.7em]
\small
\faGithub\ \textbf{\theTool:}\ 
\href{https://github.com/ginaecho/protoguard-session-typed-agents}
{\texttt{https://github.com/ginaecho/protoguard-session-typed-agents}}
}

\iclrfinalcopy

\newcommand{\MPST}[0]{{\textsc{MPST}}\xspace}

\usepackage[table]{xcolor}
\usepackage[nomargin,inline,index,%
  status=draft 
]{fixme} 
\fxusetheme{colorsig}

\FXRegisterAuthor{fxGC}{anfxGC}{GC}
\FXRegisterAuthor{fxPH}{anfxPH}{PH}
\FXRegisterAuthor{fxYL}{anfxYL}{YL}
\FXRegisterAuthor{fxNY}{anfxNY}{NY}

\DeclareRobustCommand{\gcstart}{\begingroup\color{black}}
\DeclareRobustCommand{\gcend}{\endgroup}
\DeclareRobustCommand{\sstart}{\begingroup\color{black}}
\DeclareRobustCommand{\send}{\endgroup}
\definecolor{trangrevision}{RGB}{0,102,76}
\DeclareRobustCommand{\trangstart}{\begingroup\color{black}}
\DeclareRobustCommand{\trangend}{\endgroup}

\DeclareRobustCommand{\PHstart}{\begingroup\color{black}}
\DeclareRobustCommand{\PHend}{\endgroup}

\DeclareRobustCommand{\phstart}{\begingroup\color{black}}
\DeclareRobustCommand{\phend}{\endgroup}
\DeclareRobustCommand{\gcnewstart}{\begingroup\color{black}}
\DeclareRobustCommand{\gcnewend}{\endgroup}

\DeclareRobustCommand{\phnewstart}{\begingroup\color{black}}
\DeclareRobustCommand{\phnewend}{\endgroup}
\DeclareRobustCommand{\revstart}{\begingroup\color{black}}
\DeclareRobustCommand{\revend}{\endgroup}

\begin{document}

\maketitle

\begingroup
\renewcommand{\thefootnote}{}
\footnotetext{Authors are listed alphabetically by surname.
$^{*}$Primary contributors. $^{\dagger}$Corresponding authors.} 
\endgroup

\begin{abstract}

LLM agent teams are commonly coordinated through workflow graphs, yet structural and input/output type checks do not ensure {\bf interaction safety}: agents may deadlock, fail to propagate decisions, or act prematurely. 
Even with a sound interaction plan, runtime deviations remain possible for LLM agents.
We introduce \theTool, a framework that specifies multi-agent interactions as formal protocols and \PHstart connects static validation with runtime governance. \PHend Building on \emph{multiparty session types} (\MPST), a formalism for modelling interactions with rigorous guarantees of communication safety and progress, 
\PHstart 
\theTool uses an LLM to draft a global protocol, checks and refines it for formal validity under \MPST, and derives a role-specific contract for each agent. 
The resulting contracts provide \emph{protocol-governed execution} through agent prompts, deterministic monitoring, pre-delivery gating, and protocol-aware scheduling.  
\PHend
Runtime enforcement keeps agent interaction within the validated protocol, preserving its guarantees by construction without constraining task-specific agent decisions.  
\phstart
We evaluate protocol-governed execution on diverse multi-agent benchmarks and LLMs. Across the evaluated benchmark--model settings, macro-averaged goal-completion rate (GCR) increases from 4.1\% \gcstart under the skills-only baseline (role-specific instructions without protocol support)\gcend{} to 98.9\% under the full configuration, while runtime enforcement eliminates delivered protocol violations. Mean execution time decreases from 249.6\,s to 47.6\,s, \sstart and runtime token cost per trial run falls by 91.5\%.\send{} 
\phnewstart 
In additional comparisons, three external workflow baselines achieve at most 22.6\% GCR. Overall, \phnewend these results demonstrate that validated and enforced interaction protocols can improve the correctness, safety, and efficiency of LLM-agent coordination, suggesting formally validated  specifications as a principled execution layer for stochastic LLM agents.
\phend

\end{abstract}

\section{Introduction}
\label{sec:intro}
LLM agents are increasingly organised into teams in which specialised roles communicate and act toward a shared objective. Yet strong individual capabilities do not by themselves ensure reliable multi-agent coordination~\citep{zhang-etal-2026-silo,cemri2025mast}, which requires \emph{\gcstart coordination correctness\gcend}, including communication structure, interaction ordering, decision propagation, and branch-dependent behaviour. Contemporary agent systems commonly encode such coordination through role-specific instructions or workflow graphs~\citep{wu2023autogen,langgraph2024,maf2025}. Tools such as Microsoft Agent Framework and Google Cloud Workflows~\citep{maf2025,googleworkflows2026} support specifying and executing workflows, but their validation does not in itself establish the communication dependencies required for \gcstart coordination correctness\gcend.

Consider the SDLC release-gate task in Figure~\ref{fig:defects}\gcstart(a)\gcend{}, where seven LLM agents \gcstart with role personas adapted from GitHub's Awesome Copilot collection~\citep{sdlcagents2026}\gcend{} coordinate a software release. An Author submits an artifact; four independent reviewers assess quality, security, architecture, and responsible AI; a Merger aggregates their verdicts; and DevOps executes the decision. The release policy permits deployment with zero objections, triggers revision and another review round with one objection, and withholds the release with two or more. \gcstart Because reviews are asynchronous, the Quality and Responsible-AI \texttt{OK}s may arrive before the Security and Architecture \texttt{NO}s. Without a protocol constraint and enforcement barrier requiring all four verdicts, the Merger may treat the currently available verdicts as complete and choose \texttt{Deploy}. The late \texttt{NO}s cannot retract a release that exposes an unauthenticated administrative endpoint and a dependency cycle. The danger is therefore a premature, irreversible action caused by incomplete fan-in, not merely an uninformed role waiting.\gcend{}

\begingroup
\setlength{\intextsep}{4pt}
\begin{figure}[H]
\centering
\includegraphics[width=0.9\linewidth]{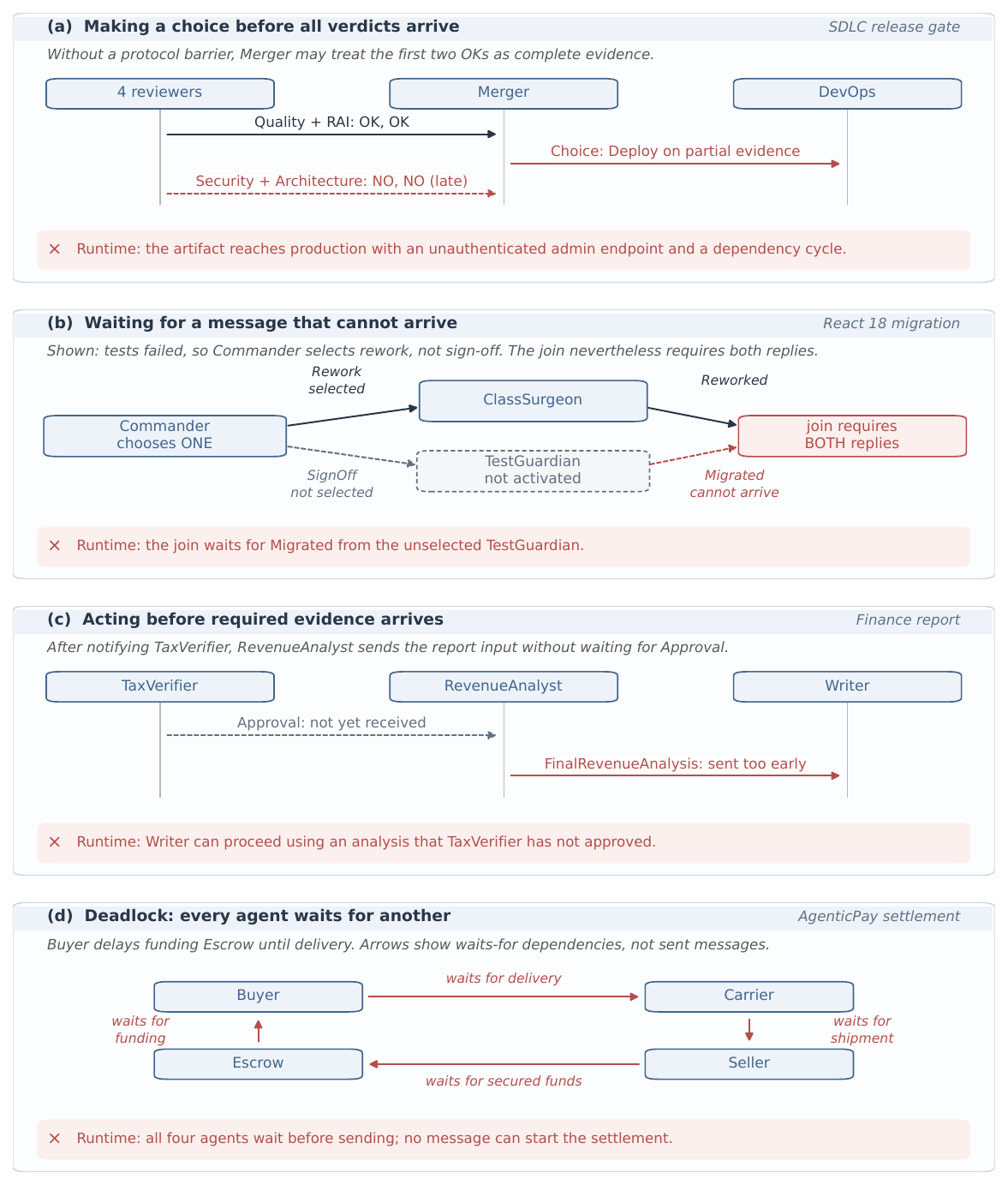}
\caption{Coordination failures: \gcstart(a) making a choice before asynchronous review fan-in completes; (b)\gcend{} waiting for a reply that cannot arrive; (c) reporting before approval; (d) circular waiting deadlock. Details in Appendix~\ref{app:defects}.}
\label{fig:defects}
\end{figure}
\endgroup

Figure~\ref{fig:defects} further shows the limitations of workflow-level validation \PHstart for \PHend diverse interaction structures, including impossible waits, premature actions, and circular dependencies. Representing such interactions as \emph{global protocols} makes the communication dependencies among roles explicit and amenable to formal analysis. 
This motivates treating multi-agent coordination as a formal specification rather than solely as workflow structure or prompt context. 
Multiparty session types (\MPST)~\citep{honda2008multiparty,honda2016jacm,scalas2019less} provide such a formalism, specifying interactions among multiple roles and supporting static validation of communication safety and progress for conforming executions. 
\PHstart
These communication guarantees, however, presuppose participant conformance, whereas stochastic LLM agents may deviate from the prescribed interaction during execution. A valid protocol alone is therefore insufficient: reliable multi-agent coordination requires both static validation of the interaction protocol and runtime governance of agent execution. 
\PHend

We introduce {\bf \theTool}, a framework for \PHstart validated and governed LLM-agent interaction through a formal interaction specification. \PHend 
\sstart\theTool takes\send{} an LLM-drafted \MPST global protocol, \PHstart with diagnostics from an \MPST toolchain guiding refinement until static validation succeeds. \PHend 
The \PHstart resulting \PHend global protocol is projected into role-local contracts that govern agent interaction at runtime. These contracts determine agent instructions and provide the basis for deterministic monitoring, enforcement, and protocol-aware scheduling, linking the validated specification to protocol-governed execution.
\sstart \theTool governs agent interaction relative to the validated protocol, not the semantic correctness of agent-generated content.\send

\phstart
We evaluate protocol-governed execution on four multi-agent benchmarks spanning diverse application scenarios and multiple underlying LLMs. Across these settings, validated and enforced interaction protocols yield substantial gains in coordination correctness, interaction safety, and efficiency, while runtime enforcement prevents protocol violations from reaching recipients. On the challenging SDLC example, \gcstart goal-completion rate\gcend{} increases from 4.7\% with role-specific instructions to 95.6\% under the full \theTool configuration, while \sstart runtime\send{} token cost per successful run falls from approximately 1.41M to 33.7K, a \gcstart 97.6\%\gcend{} reduction. 
\phnewstart 
We further compare \theTool with an LLM-generated deterministic state machine and two established agent workflow 
frameworks. These baselines achieve at most 22.6\% goal-completion rate, providing additional evidence for the benefits of validated coordination. \phnewend{}Collectively, these findings support  \phnewstart formally validated \phnewend{}interaction specifications as a basis for governing stochastic multi-agent execution.
\phend

Our contributions are threefold. First, we develop a \emph{validator-guided protocol construction pipeline} that \PHstart integrates LLM drafting, formal static validation,  
and diagnostic-guided refinement. \PHend 
Second, we introduce \emph{protocol-governed execution}, in which \PHstart deterministic runtime controls for monitoring, enforcement, and scheduling are derived from role-local contracts. \PHend 
Finally, we provide a \emph{systematic evaluation} across diverse multi-agent tasks and models, \PHstart measuring \gcstart coordination\gcend{} correctness, \gcstart interaction\gcend{} safety, and efficiency, analysing the effects of individual runtime mechanisms, \phnewstart and benchmarking against existing workflow approaches. \phnewend{}
\PHend

\section{Related work}
\label{sec:related}
\noindent
{\bf Multi-agent LLM Coordination and Orchestration. } 
Multi-agent LLM systems coordinate specialised agents through conversational interaction~\citep{wu2023autogen,hong2024metagpt} and graph- or workflow-based orchestration~\citep{langgraph2024,maf2025}. \gcstart Industrial methodologies such as AWS AI-DLC~\citep{awsaidlc2026} likewise structure software delivery as phase-gated agent workflows, enforcing stage ordering and human approval through deterministic hooks. \gcend Recent work has also explored structured procedural representations for individual agents: GraphSkillEvo~\citep{sun2026graphskillevo} represents agent skills as graph-structured natural-language artifacts and optimises their workflow structure through evolutionary search. Other studies examine coordination under varying communication topologies and team sizes~\citep{DBLP:journals/corr/abs-2507-08616}, distributed information~\citep{zhang-etal-2026-silo}, asynchronous long-horizon planning~\citep{DBLP:conf/iclr/Gonzalez-Pumariega25}, and resource contention under different communication structures and action protocols~\citep{hasan2026dpbenchstructuraldeterminantsmultiagent}. Complementary failure analyses characterise recurring breakdowns in inter-agent coordination~\citep{cemri2025mast}. 
\gcstart Workflow design and empirical analysis alone do not establish communication safety or deadlock freedom. \theTool addresses this gap through statically validated multiparty protocols that govern execution. \gcend

\noindent
{\bf Formal Specification and Enforcement for LLM Agents. }  
A growing body of work applies specifications and runtime constraints to LLM agents. AgentSpec~\citep{wang2025agentspec} provides programmable rules and enforcement strategies over agent actions, while Agent-C~\citep{DBLP:journals/corr/abs-2512-23738} targets temporal safety properties over tool-call sequences. Path-based governance~\citep{kaptein2026runtimegovernanceaiagents} constrains behaviour along execution paths, and VIGIL~\citep{DBLP:journals/corr/abs-2606-26524} checks traces against temporal, argument, and value-flow policies. VeriGuard~\citep{DBLP:journals/corr/abs-2510-05156} more closely couples offline specification and verification with online monitoring, while 
ST-WebAgentBench~\citep{stwebagent2025} evaluates policy compliance of individual agents. \theTool differs in its multiparty formulation: role-specific constraints are derived from a checked team-level interaction rather than specified independently for individual agents or execution traces. TraceFix~\citep{xia2026tracefix} model-checks LLM-written per-agent PlusCal with TLC but leaves step order to prompts at runtime; \theTool, using local role contracts projected from the global protocol, deterministically gates every message and value-dependent decision before delivery and invokes only enabled roles.

\noindent
{\bf Formal Protocols for Distributed Interaction. } 
Our formal foundation \PHstart is \PHend Multiparty Session Types (\MPST)~\citep{honda2008multiparty,honda2016jacm}, which relate global protocols to participant-local behaviour and provide communication safety and progress for conforming executions. Monitored session types~\citep{bocchi2013monitoring,bocchi2017tcs} \PHstart facilitate runtime conformance checking through local monitoring. \PHend Session types further enable constraints over communicated values~\citep{bocchi2010contract,chen2012stateful}, while gradual session types~\citep{igarashi2017gradual} mediate between typed protocols and dynamically typed endpoints. \theTool brings this global-to-local discipline to stochastic LLM-agent coordination, supported by practical \MPST tooling~\citep{DBLP:conf/fct/YoshidaZF21}.

\section{Multiparty Session Types}
\label{sec:background}
Our framework, \theTool, builds on \emph{multiparty session types} (\MPST)~\citep{honda2008multiparty,honda2016jacm,scalas2019less}, a formalism for describing communication among multiple participants with established guarantees of communication safety and progress. An \MPST \emph{global protocol} specifies the participating roles, message exchanges, sequencing, branching, and recursion. A global protocol is \emph{projectable} when a \emph{local protocol} can be derived for each role, characterising the messages that role may send and receive throughout the interaction.

Projectability requires compatibility among the role-local protocols. In particular, when a participant's behaviour depends on a choice made by another role, the selected branch must be observable to that participant, a property known as \emph{knowledge of choice}. For a well-formed global protocol, conforming participants do not become blocked waiting for messages that cannot be produced~\citep{honda2008multiparty,honda2016jacm}. Independent interactions remain unordered, preserving concurrency permitted by the global protocol.
Runtime conformance can be verified against projected local protocols~\citep{bocchi2013monitoring,bocchi2017tcs}, while stateful assertions~\citep{chen2012stateful} allow protocol constraints to depend on values accumulated across interactions.


We instantiate \MPST with \nuScr~\citep{DBLP:conf/fct/YoshidaZF21}, a practical protocol specification and verification toolchain supporting validation and projection. Global protocols accepted by \nuScr are projected into role-local protocols that form the contracts used by \theTool for agent configuration and runtime governance in Section~\ref{sec:framework}. 

\section{\theTool: Protocol-Governed LLM Agent Coordination}
\label{sec:framework}

\begin{figure}[t]
\centering
\includegraphics[width=\linewidth]{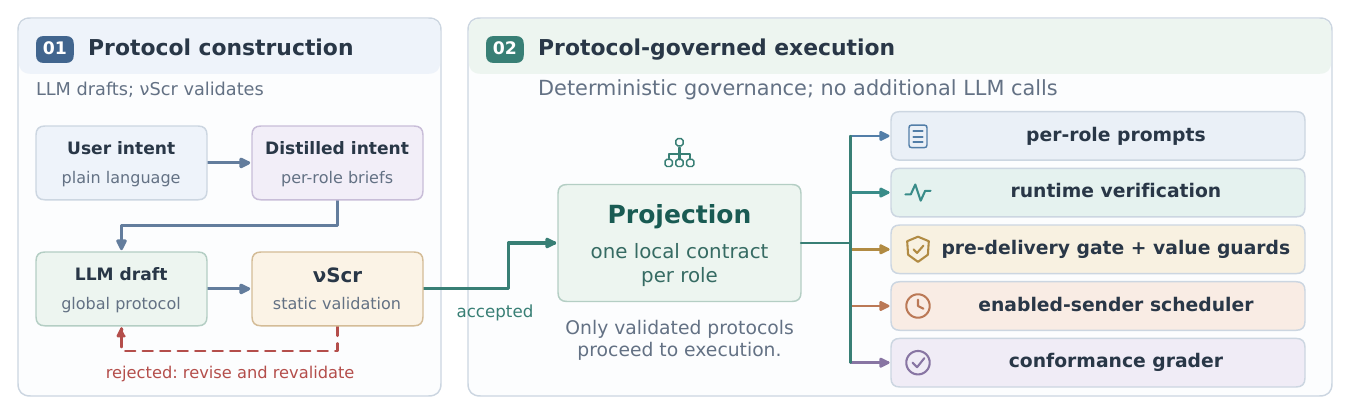}
\caption{
\PHstart
The \theTool framework. Protocol construction refines LLM-drafted global protocols through static validation; protocol-governed execution projects the validated protocol into role-local contracts for agent prompting and deterministic runtime governance.
\PHend}
\label{fig:pipeline}
\end{figure}

\begin{figure}[t]
\centering
\includegraphics[width=\linewidth]{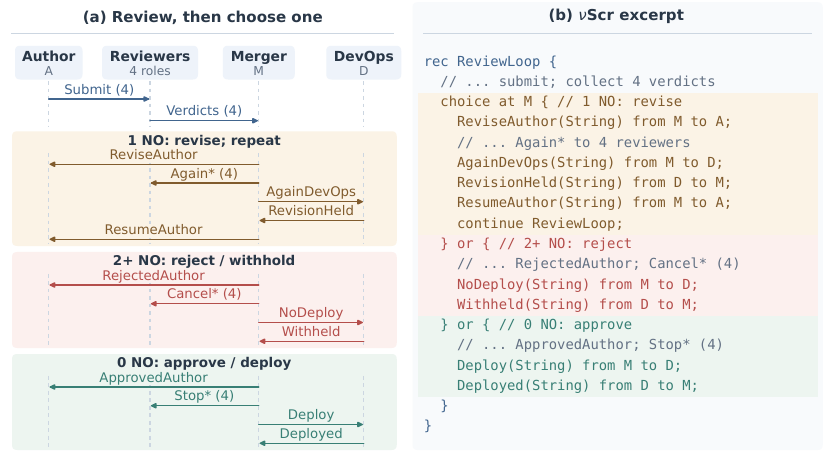}
\caption{
\PHstart
SDLC release-gate interaction and corresponding \nuScr representation. (a) The release-gate interaction, with \gcstart all three branches shown\gcend{} and four independent reviewers grouped for display. (b) An excerpt of the corresponding \nuScr protocol; comments abbreviate required messages and declarations are omitted. Verdict-count conditions are encoded in the refinement sidecar.
\PHend}
\label{fig:sdlc}
\end{figure}

\PHstart
As shown in Figure~\ref{fig:pipeline}, \theTool operates in two phases: \emph{protocol construction} produces a validated global protocol, 
and \emph{protocol-governed execution} derives role-local contracts for agent configuration, monitoring, enforcement, scheduling, and conformance grading. 
We illustrate the framework through the SDLC example introduced in Section~\ref{sec:intro}, with its release-gate interaction depicted in Figure~\ref{fig:sdlc}(a): Architecture alone returns \texttt{NO}, triggering revision; four fresh \texttt{OK} verdicts on the corrected artifact then permit deployment.
\PHend

\subsection{Protocol Construction}
\label{sec:construction}

\noindent
\PHstart
{\bf \sstart Protocol Drafting.\send{} } An LLM drafts the global protocol and a refinement sidecar encoding value-dependent policy\sstart; frontier LLMs know Scribble~\citep{yoshida2013scribble}, the decade-old predecessor of \nuScr\send{}. Figure~\ref{fig:sdlc}(b) \sstart shows an excerpt; a specialized SLM drafter for faster, validity-oriented drafting is separate work (Appendix~\ref{app:construction}).\send{}
\PHend

\noindent
\PHstart
{\bf Static Validation. } \theTool submits each candidate global protocol to \nuScr for validation of the structural conditions required for projection, with diagnostics returned for violations. 
In SDLC, Omitting \texttt{AgainDevOps}  leaves DevOps uninformed of the revision branch before sending \texttt{RevisionHeld}, violating knowledge of choice.
\PHend

\noindent
\PHstart
{\bf Protocol Refinement. } Failed static validation triggers iterative refinement: the drafter incorporates \nuScr diagnostics into repairs and resubmits candidates until static validation succeeds. In SDLC, restoring \texttt{AgainDevOps}  enables the \texttt{RevisionHeld} / \texttt{ResumeAuthor} handshake before the next review round. 
The complete \nuScr specification of the SDLC example is in Appendix~\ref{app:protocol}.
\PHend

\subsection{Protocol-Governed Execution}
\label{sec:governed}
\begin{figure}[t]
\centering
\includegraphics[width=\linewidth]{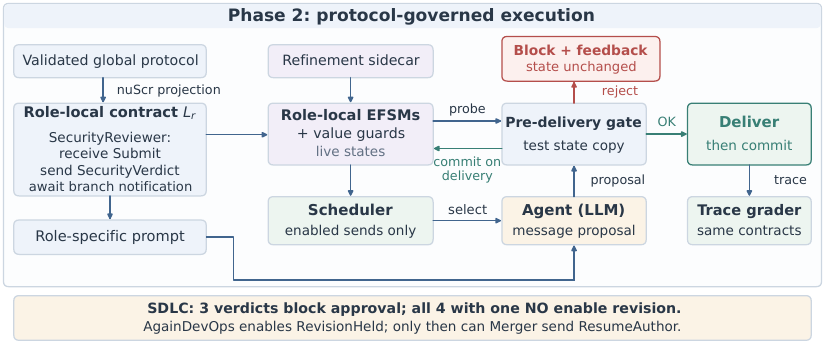}
\caption{\PHstart Contract-derived mechanisms for protocol-governed execution. Projected role-local contracts determine agent prompts, EFSM monitors, value guards, and enabled-sender scheduling. The pre-delivery gate commits state only for accepted messages, while conformance grading replays traces against the same contracts. All governance mechanisms are deterministic and require no additional LLM calls. \PHend}
\label{fig:guards}
\end{figure}

\PHstart
Figure~\ref{fig:guards} summarises the contract-derived execution mechanisms in protocol-governed execution.
\PHend

\noindent
\PHstart
{\bf Contract Projection and Agent Configuration. }  Once static validation succeeds, \nuScr projects the global protocol into a local protocol \(L_r\) for each role \(r\). 
The same \(L_r\) determines that role's instructions and runtime contract. In SDLC, SecurityReviewer receives \texttt{Submit}, sends \texttt{SecurityVerdict}, and awaits Merger's branch notification without access to the other reviewers' contracts.
\PHend

\noindent
\PHstart
{\bf Runtime Verification and Enforcement. } 
During execution, each role’s projected contract is represented as an extended finite-state machine (EFSM). A deterministic monitor checks each proposal’s peers, label, and payload against its live state without LLM calls. \theTool enforces these decisions through a pre-delivery gate that tests a copy of the monitor state, committing state only upon delivery; rejected proposals are blocked and return diagnostics without changing live state. 
\phnewstart The proposing role may subsequently retry, subject to a limit on consecutive non-progress turns~(Appendix~\ref{app:recovery}).\phnewend{}
In SDLC, reordered verdicts remain admissible, while approval after only three replies is blocked. 
\PHend

\noindent
\PHstart
{\bf Value-Dependent Enforcement. } Structural conformance alone does not capture decisions conditioned on communicated values. A refinement sidecar augments the monitor with payload predicates and stateful choice guards. Guards fail closed on missing evidence and bind verdicts to each review round, preventing stale evidence from enabling a decision. In SDLC, one  \texttt{NO}  permits revision, whereas approval and deployment require four fresh \texttt{OK} verdicts.
\PHend

\noindent
\PHstart
{\bf Protocol-Aware Scheduling. } Runtime enforcement constrains message delivery but does not determine which roles are eligible to act. The scheduler invokes only roles with an enabled outgoing transition in the live monitor state, avoiding LLM calls to waiting roles. In SDLC, reviewers become independently eligible after \texttt{Submit}; Merger cannot decide before all four verdicts arrive, and DevOps cannot acknowledge a branch before receiving its notification. 
\PHend

\noindent
\PHstart
{\bf Conformance Grading. } After execution, \theTool assesses conformance by replaying the recorded interaction trace against the projected contracts. Replay applies the same structural and value constraints, checking the revision handshake and branch notifications; in SDLC, \texttt{Deployed} alone does not establish completion.
\PHend

\section{Experiments}
\label{sec:experiments}
We evaluate protocol-governed execution on four multi-agent benchmarks spanning complementary coordination challenges and multiple underlying LLMs. 
Specifically, we address \gcnewstart four\gcnewend{} research questions: 
\begin{enumerate*}
\item[{\bf (RQ1)}]  To what extent does protocol-governed execution improve \gcstart coordination\gcend{} correctness and \gcstart interaction\gcend{} safety across different coordination structures and models?
\item[{\bf (RQ2)}]  To what extent does protocol governance improve token and execution-time efficiency? 
\item[{\bf (RQ3)}] Which runtime mechanisms account for the observed gains?
\item[{\phnewstart\bf (RQ4)\phnewend}] \phnewstart How does \theTool compare with deterministic state machines and agent frameworks lacking validated protocols?\phnewend
\end{enumerate*}

\subsection{Experimental Setup}
\label{sec:setup}

\paragraph{Benchmarks.} 
\phstart We consider four multi-agent tasks spanning diverse domains and coordination structures (Table~\ref{tab:benchmark-design}): \phend
AgenticPay~\citep{agenticpay2025}, React 18~\citep{awesomecopilot2025}, Finance, and an SDLC release gate.
\sstart Our AgenticPay-derived task\send{} models a four-party transaction among a buyer, seller, carrier, and escrow service, where individually plausible payment and delivery constraints can induce circular waiting and require an escrow-first interaction order.
React 18 describes a six-role software-migration workflow involving migration, testing, rework, and sign-off through branching and iterative repair.
Finance\gcstart, motivated by a business use case we encountered in industry,\gcend{} is a six-role financial reporting workflow where revenue classification determines a value-dependent audit path before report generation. 
SDLC\gcstart, our running example introduced in Section~\ref{sec:intro},\gcend{} represents a seven-role release process where four independent reviewers assess an artifact and a Merger aggregates their verdicts to determine deployment (zero objections), revision (one objection), or withholding (two or more objections).
\gcstart The challenge is coordinating concurrent reviews and asynchronous verdict aggregation: Merger must collect all four current-round verdicts before deciding and notify all affected roles.\gcend

\begin{table}[t]
\centering
\small
\caption{\PHstart Coordination challenges represented by the four multi-agent benchmarks. \PHend}
\label{tab:benchmark-design}
\begin{tabular}{llp{4.3cm}p{4.3cm}}
\toprule
\textbf{Benchmark} & \textbf{Roles} & \textbf{Coordination challenge} & \textbf{What it stresses} \\
\midrule
AgenticPay & 4 & Circular wait / settlement ordering & deadlock avoidance \\
React 18 & 6 & Rework vs.\ sign-off & branching + recursion \\
Finance & 6 & Approval-dependent reporting & ordering + value dependency \\
SDLC & 7 & \leavevmode\gcstart Concurrent reviews\gcend & \leavevmode\gcstart async verdict aggregation\gcend \\
\bottomrule
\end{tabular}
\end{table}

\paragraph{Execution Evaluation.}
\phstart
We assess \gcnewstart RQ1--RQ3\gcnewend{} through  five progressively governed configurations (\config{1}--\config{5}). \config{1} (\emph{no protocol}) \gcstart is the skills-only baseline, relying on role-specific instructions alone\gcend{};
\config{2}  (\emph{global protocol}) provides the validated global protocol as context; \config{3}  (\emph{local projection}) instead supplies each role its local contract; 
\config{4}  (\emph{+ enforcement}) adds the pre-delivery gate; and \config{5}  (\emph{+ scheduling})\gcstart, the full \theTool configuration,\gcend{} additionally enables protocol-aware scheduling. Each successive configuration introduces one mechanism while task inputs, roles, artifacts, and execution limits remain fixed, enabling controlled comparisons between adjacent configurations. 
\phnewstart  \config{1} prompts include task text, team-wide role descriptions, role-specific skills, a stop condition, and 
task-dependent coordination guidance~(Appendix~\ref{app:c1prompts}). For RQ4, we compare \config{5} with an LLM-generated deterministic state machine and two agent frameworks that do not use validated protocols.\phnewend{}
\phend

\paragraph{Metrics.}
We consider goal-completion grading (GCG), goal-completion rate (GCR), protocol violations, catastrophic actions, token efficiency, and execution time. GCG \sstart asks whether\send{} the \gcstart specified interaction goals\gcend{} \sstart were satisfied\send{}, whereas GCR \gcstart \sstart asks whether the complete execution succeeded under the benchmark's criteria. Specifically,\send{} Finance and SDLC additionally assess policy application, branch execution, and terminal behaviour; AgenticPay and React~18 use their reported all-goals-pass criteria. For the latter two benchmarks, the same score therefore appears in both rows of Figure~\ref{fig:results-a}; it is not a separate, stricter grade. Appendix~\ref{app:othercases} details these checks and their limitations\gcend{}. \gcnewstart Does a completed interaction correspond to a correct task outcome? Appendices~\ref{app:buildtest} and~\ref{app:analyses} examine this with a real build and real tests on React~18 and with outcome checks of the original trials.\gcnewend{}
\trangstart Catastrophic actions are \sstart benchmark-specific failure flags, including premature actions and, where specified, stalled completion; they are\send{} recorded separately from GCR. \trangend
\trangstart
Token efficiency divides the total tokens consumed across all trials of a \gcstart configuration\gcend{}, including trials that failed, by that \gcstart configuration's\gcend{} number of successful executions, so a \gcstart configuration's\gcend{} cost reflects tokens spent on both successes and failures. Execution time is the wall-clock duration from trial start to completion or failure.
\sstart Token and timing measurements cover runtime execution \phnewstart for all configurations;\phnewend{} 
one-time protocol construction, reused across all trials, is excluded.\send
\trangend

\paragraph{Models and Experimental Scale.}
\trangstart

\phstart
\sstart We aim to test whether protocol support provides consistent benefits across model families and capability tiers, not to compare the latest releases. We therefore select flagship and smaller models from proprietary and open-weight families:\send{} GPT-5.4~\citep{openai2026gpt54}, GPT-5-mini~\citep{openai2025gpt5}, DeepSeek-V4-Pro~\citep{deepseekai2026deepseekv4highlyefficientmilliontoken}, and DeepSeek-V4-Flash~\citep{deepseekai2026deepseekv4highlyefficientmilliontoken}.
Each benchmark is evaluated under configurations \config{1}--\config{5} with 30 repetitions per model--configuration pair. Finance and AgenticPay each comprise 600 trials. SDLC spans three scenarios -- approval, withholding, and revision followed by approval -- while controlling reviewer-specific evidence rather than scripting reviewer verdicts, yielding 1,800 trials. React 18 follows the same design, with a small number of cells containing fewer than 30 repetitions (Appendix~\ref{app:othercases}). Execution failures are retained as unsuccessful trials.
\phend

\subsection{Effectiveness of Protocol-Governed Execution}
\label{sec:execution-results}

We first assess protocol-governed execution in terms of \gcstart coordination\gcend{} correctness and \gcstart interaction\gcend{} safety (RQ1) and token and execution-time efficiency (RQ2). \phstart Throughout Sections~\ref{sec:execution-results}--\ref{sec:ablation}, we report equal-weight macro-averages across the 16 benchmark--model combinations for each configuration, with timing summaries based on the per-combination medians. \sstart These averages retain each benchmark's completion and catastrophe criteria rather than imposing a uniform success or safety predicate.\send{} Figures~\ref{fig:results-a}--\ref{fig:results-b} present the detailed results; complete numerical data are provided in Appendices~\ref{app:permodel}--\ref{app:othercases}. \phend


\begin{figure}[t]
\centering
\configplot{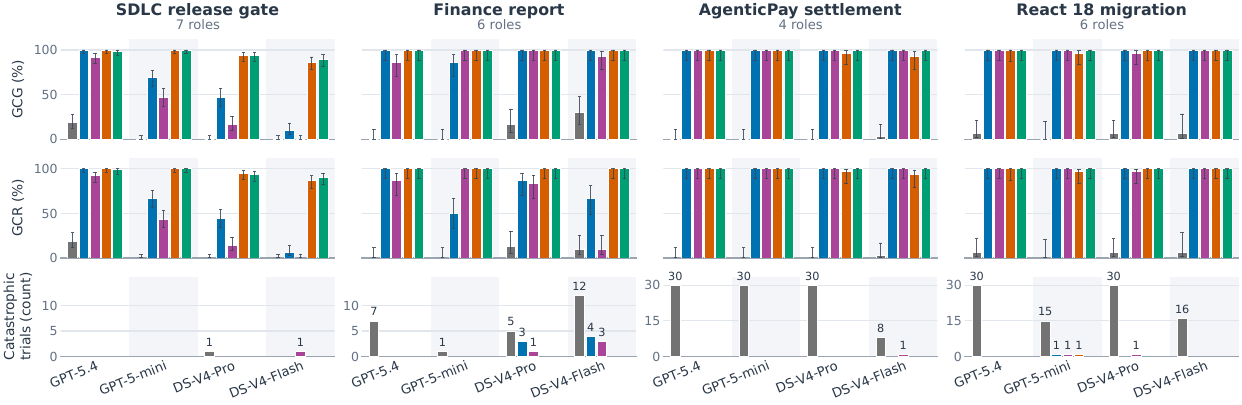}
\caption{
\PHstart
\gcstart Coordination\gcend{} correctness and \gcstart interaction\gcend{} safety across benchmarks, models, and \gcstart configurations \config{1}--\config{5}\gcend{}. Rows report GCG, GCR, and catastrophic actions; rate bars show Wilson 95\% confidence intervals. Full results are provided in \gcstart Appendices~\ref{app:permodel}--\ref{app:othercases}\gcend.
\PHend}
\label{fig:results-a}
\end{figure}

\begin{figure}[t]
\centering
\configplot{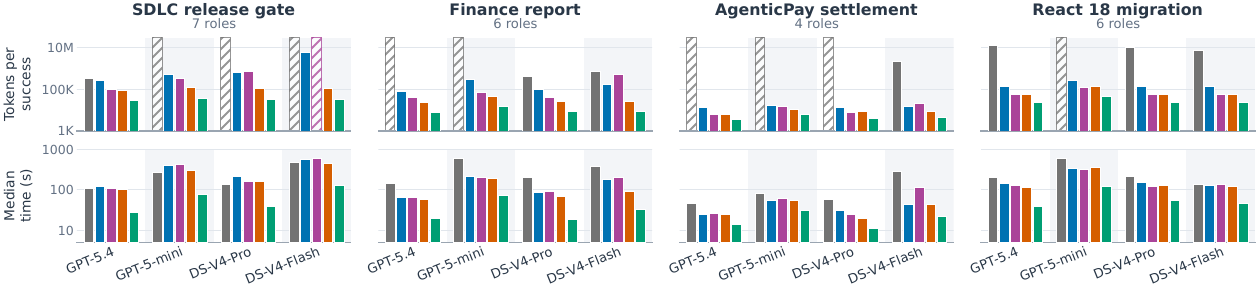}
\caption{
\PHstart
Token and execution-time efficiency under protocol-governed execution across benchmarks, models, and \gcstart configurations \config{1}--\config{5}\gcend{}. Rows report \sstart total tokens (including failed trials) divided by trials passing benchmark-specific GCR checks,\send{} and median wall-clock execution time, both on log scales. Hatched token bars indicate \sstart zero successes (undefined ratio)\send{}.
\PHend}
\label{fig:results-b}
\end{figure}

\noindent
{\bf \gcstart Coordination\gcend{} Correctness. } Protocol-governed execution substantially improves end-to-end coordination. \gcstart Macro-averaged GCG rises from 5.5\% under \config{1} to 99.0\% under \config{5};
macro-averaged GCR rises from 4.1\% under \config{1} to 98.9\% under \config{5}.
Providing protocol context helps, but enforcement and scheduling yield the highest completion rates.\gcend{}
\sstart \config{1}'s low completion is consistent with the challenge of coordinating cross-role dependencies, evidence-dependent decisions, rework, and consistent termination through role-specific instructions alone, without a validated interaction protocol.\send{}

\noindent
{\bf \gcstart Interaction\gcend{} Safety.}
Protocol governance prevents invalid communication from reaching recipients. \gcstart No delivered protocol violations are recorded under \config{4} or \config{5}, although agents can still propose invalid actions despite receiving local contracts. The macro-averaged catastrophic-trial rates are 50.7\%, 1.7\%, 1.5\%, 0.2\%, and 0\% under \config{1}--\config{5}, respectively. These use benchmark-specific criteria, including stalled completion where specified, rather than a uniform irreversible-action criterion.\gcend{} Thus, within the evaluated executions, enforcement eliminates delivered protocol violations, \phstart while the full configuration records no catastrophic trials. \phend

\noindent
{\bf Efficiency.}
\phstart
Protocol-governed execution substantially reduces execution time: the mean of the 16 per-combination median execution times falls from 249.6\,s under \config{1} to 47.6\,s under \config{5}, an 80.9\% reduction. Scheduling provides an additional token-efficiency gain, reducing mean tokens per success \gcstart by approximately 66.3\% from \config{4} to \config{5}\gcend{}. We do not average tokens per success for \config{1} or \config{3}, where some combinations have no successful trials. \sstart Pooling all trials instead, tokens per success fall from 3.49M under \config{1} to 24.0K under \config{5} (99.3\%; further analyses in Appendix~\ref{app:analyses}).\send{}
\phend


\subsection{Component Ablation}
\label{sec:ablation}

We then analyse which components of protocol-governed execution account for the observed gains (RQ3). \gcstart Configurations \config{1}--\config{5}\gcend{} in Figures~\ref{fig:results-a} and~\ref{fig:results-b} progressively \gcstart introduce\gcend{} global protocol context, local projection, runtime enforcement, and protocol-aware scheduling, with other conditions fixed.

\noindent
{\bf Global Protocol and Local Projection. }
Providing a validated protocol as context improves coordination over the no-protocol baseline \gcstart (\config{1})\gcend{} but does not ensure conformance. \gcstart The global-protocol configuration \config{2} reaches 88.3\% macro-averaged GCG and 82.6\% GCR; role-local contracts under \config{3} reach 83.3\% GCG and 76.7\% GCR. Projection reduces the protocol context exposed to each agent, but does not by itself improve completion over global context or prevent delivered violations.\gcend{} These results distinguish protocol information from enforcement: global and local specifications can guide agent behaviour, while neither guarantees conformance without runtime enforcement.

\noindent
{\bf Runtime Enforcement. }
Enforcing the projected contracts at delivery substantially improves \gcstart coordination\gcend{} correctness and \gcstart interaction\gcend{} safety. \gcstart Adding the pre-delivery gate from \config{3} to \config{4} raises macro-averaged GCG from 83.3\% to 98.0\% and GCR from 76.7\% to 98.0\%, with no recorded delivered protocol violations. The benchmark-specific catastrophic-trial rate falls from 1.5\% to 0.2\%, but is not yet zero.\gcend{} Contract availability therefore does not imply conformance: providing agents with a validated contract guides interaction, whereas pre-delivery enforcement prevents structurally or value-inconsistent actions from affecting other roles.

\noindent
{\bf Protocol-Aware Scheduling. }
Scheduling provides a further efficiency gain by restricting invocation to roles with enabled outgoing transitions. \gcstart Whereas \config{4} gates outputs without eligibility-based role selection, \config{5} additionally avoids invoking ineligible roles, reducing opportunities for idle or premature actions. Macro-averaged GCG rises from 98.0\% to 99.0\% and GCR from 98.0\% to 98.9\%, with zero delivered violations in both configurations; the mean of per-combination median execution times falls from 145.6\,s to 47.6\,s (a 67.3\% reduction).\gcend{} 
\phnewstart The \config{4}-to-\config{5} completion gain is small and statistically uncertain; scheduling therefore primarily improves efficiency by suppressing idle and premature invocations. \phnewend{}

The ablation reveals distinct roles for the runtime mechanisms. Global and local protocol specifications provide agents with structured interaction context, with local projection reducing role-irrelevant context and token overhead. Enforcement makes the projected contracts binding at communication boundaries, while scheduling suppresses unnecessary and premature invocations without compromising \gcstart coordination\gcend{} correctness or \gcstart interaction\gcend{} safety. The observed gains therefore arise from the composition of these mechanisms rather than from protocol prompting alone.

\subsection{\phnewstart Comparison with Alternative Workflow Implementations\phnewend}
\label{sec:baselines}

\phnewstart
For RQ4, we compare three external baselines representing deterministic control and LLM-based orchestration on the same tasks and roles as \config{1}. \textbf{\config{1}-FSM} implements an LLM-generated Python state machine, while \textbf{\config{1}-MAF} and \textbf{\config{1}-LangGraph} employ Microsoft Agent Framework~\citep{maf2025} and LangGraph~\citep{langgraph2024}, respectively, with an LLM orchestrator selecting the next role. Without validated protocols, an independent LLM judge assesses their traces against user intent, including step order and final outcomes (Appendix~\ref{app:baselines}).

\begin{figure}[t]
\centering
\includegraphics[width=\linewidth]{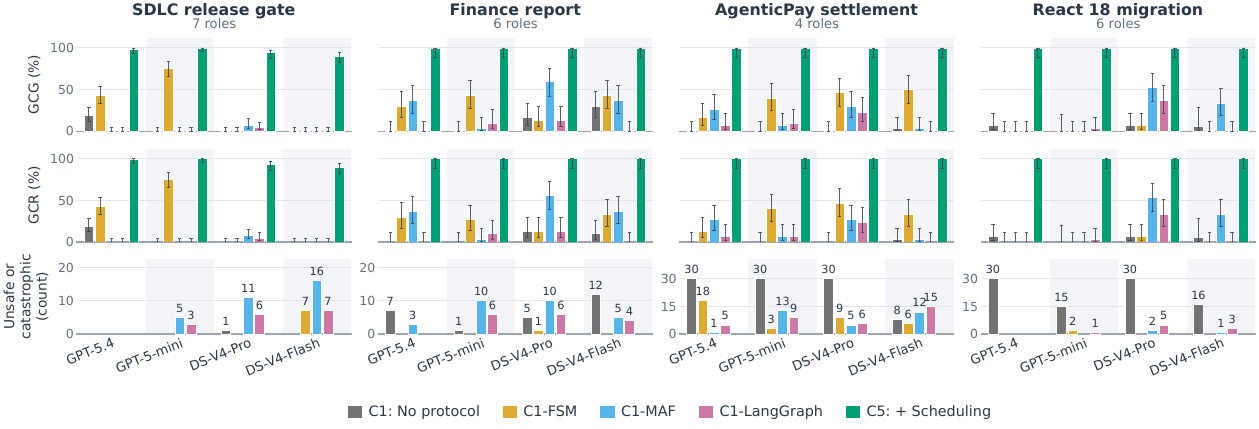}
\gcnewstart
\caption{
\phnewstart
External workflow baselines against \config{1} and \config{5}: correctness and safety (720 trials per baseline; independent LLM judge). Rows: GCG and GCR (Wilson 95\% intervals), and trials with an unsafe action (baselines) or a catastrophe (\config{1}, \config{5}).
\phnewend}
\label{fig:extended}
\gcnewend
\end{figure}

\begin{figure}[t]
\centering
\includegraphics[width=\linewidth]{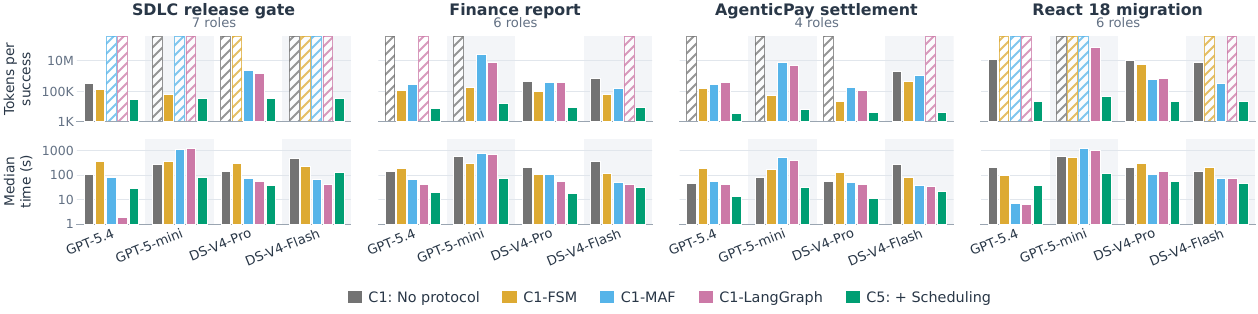}
\gcnewstart
\caption{External workflow baselines against \config{1} and \config{5}: efficiency. Rows: tokens per GCR success and median wall-clock execution time (log scales; hatched: no successes).}
\label{fig:extended-b}
\gcnewend
\end{figure}

As shown in Figures~\ref{fig:extended} and~\ref{fig:extended-b}, the external baselines achieve at most 22.6\% macro-averaged GCR, compared with 98.9\% under \config{5}, consume 25–462 times as many tokens per success, and take unsafe actions in 8.6--15.1\% of trials on average, whereas \config{5} has no catastrophic trial. Deterministic execution alone does not guarantee workflow correctness: \config{1}-FSM records only 22.6\% GCR despite enforcing an LLM-generated workflow. Static validation detects protocol faults before execution: only 1 of the 60 protocols derived from the \config{1}-FSM controllers passes static validation (Appendix~\ref{app:baselines}). With a validated protocol, GCR reaches 82.6\% when provided as context (\config{2}) and 98.9\% with enforcement and scheduling (\config{5}). These results favour validated coordination and runtime governance over the evaluated generated workflows and orchestrators, but do not establish superiority over an equivalently specified deterministic workflow.

\phnewend 


\section{Conclusion, Limitations, and Future Work}
\label{sec:conclusion}

We presented \theTool, a framework for LLM-agent coordination connecting static protocol validation with deterministic runtime governance. 
LLM-drafted global protocols are validated against \MPST requirements and projected into role-local contracts for agent prompting, monitoring, pre-delivery enforcement, scheduling, and conformance grading. Across benchmarks \phnewstart and external workflow comparisons,\phnewend{} protocol-governed execution substantially improves \gcstart coordination\gcend{} correctness, prevents delivered protocol violations, and reduces \sstart runtime\send{} token and execution-time costs.  These results establish formal interaction specifications as a foundation for governing stochastic multi-agent execution through validated and enforceable coordination protocols.

Several limitations bound these findings. Protocol conformance guarantees adherence to the specified interaction structure, but not the semantic correctness or factual accuracy of message contents. Static validation likewise does not establish that a protocol faithfully captures the intended task.
\sstart The runtime evaluation takes validated protocols as given; translating intents into faithful protocols is separate work, with a preliminary study in Appendix~\ref{app:construction}.\send{}
Future work includes extending formal protocol governance along  two dimensions. First, richer protocol models incorporating concurrency, dynamic participation, recovery, and interaction constraints can broaden applicability to larger and more heterogeneous agent systems.  Second, direct linkage between accepted protocols and downstream runtime campaigns will enable evaluation of protocol-governed execution across increasing team sizes, interaction complexity, and model capabilities. More broadly, these directions advance formal specifications from coordination artifacts toward a reusable execution substrate for reliable multi-agent LLM systems.

\label{end:maintext}

\section*{AI Use Statement}
\gcstart
Generative AI tools, including GitHub Copilot, assisted with manuscript drafting and editing, literature and source discovery, reference formatting, and LaTeX preparation. Generative AI was also used to draft natural-language benchmark material. Within the research workflow, LLMs draft and refine global protocols and support the exploratory semantic assessments \sstart reported separately in\send{} Appendix~\ref{app:construction}; the evaluated agent teams are themselves LLM-based, as specified in Section~\ref{sec:setup}. These uses are distinct from the deterministic static validation and runtime verification mechanisms. The authors have reviewed the AI-assisted work and take responsibility for the final submission, including its text, claims, references, and research artifacts.
\gcend

\section*{Ethics Statement}
\gcstart
This work studies protocol-governed interaction in controlled multi-agent benchmarks. Protocol conformance is not a guarantee of factual accuracy, unbiased decisions, security, or suitability for deployment in financial or software-release systems. A formally valid protocol can still encode an inappropriate policy, and a conforming agent can produce incorrect or harmful content. Real-world use therefore requires human oversight, task-specific risk assessment, appropriate access controls, and independent evaluation of message contents and downstream actions. Use and redistribution of third-party agent definitions and benchmark materials must respect their licenses and attribution requirements; shared prompts and traces should exclude credentials, personal data, and confidential information.
\gcend

\section*{Reproducibility Statement}
\gcstart
Section~\ref{sec:framework} describes protocol construction and protocol-governed execution, and Section~\ref{sec:setup} specifies the benchmarks, execution \gcstart configurations\gcend{}, models, metrics, and trial design. Appendix~\ref{app:construction} details the \gcstart separate drafter's training and evaluation procedure\gcend{}; Appendix~\ref{app:protocol} provides the SDLC protocol; and Appendix~\ref{app:defects} documents the coordination-defect examples and their checks. Appendices~\ref{app:permodel}--\ref{app:othercases} report results by model, scenario, and benchmark. Recomputing metrics from recorded traces is distinct from rerunning the LLM experiments: model stochasticity, API availability, provider updates, and service load can affect fresh outputs and timings. The \gcstart trained-drafter pilot\gcend{} and runtime evaluations use distinct artifact lineages, as discussed in \sstart Appendix~\ref{app:construction}.\send{} \sstart The anonymized supplementary material provides the code, protocols, and per-trial execution traces for all four benchmarks, with a script that recomputes the trace-derived table entries. \gcnewstart That script covers the main evaluation (Figures~\ref{fig:results-a} and~\ref{fig:results-b} and Appendices~\ref{app:permodel}--\ref{app:othercases}). Appendix~\ref{app:recovery} describes how the main evaluation runs, including the \config{1} prompts and recovery after rejection; Appendices~\ref{app:baselines} and~\ref{app:buildtest} describe the baselines without a validated workflow and the real build-and-test experiment, and Appendix~\ref{app:analyses} reports outcome checks and statistical analyses of the main evaluation. The supplementary material also provides the saved \config{1} system prompts of all 23 roles with each benchmark's execution settings, and reports an intent-fidelity audit: checked requirement by requirement by an LLM and by an author, the four evaluated protocols are faithful to their user intents.\gcnewend\send
\gcend

\subsubsection*{Acknowledgments}

We thank the reviewers and area chairs for their constructive
feedback and the organising committee for their efforts
throughout the review process. We also thank Dr.~Olga Ivina,
Dr.~Evangelos Theodoridis, and the Engineering and Architecture
Group (EAG) at Microsoft Frontier Co.\ for their support. The research at
Oxford was partially supported by EPSRC EP/T006544/2,
EP/T014709/2, EP/Z533749/1, EP/Y005244/1, EP/V000462/1,
EP/X015955/1, and EP/N027833/2; Horizon EU TaRDIS 101093006
(UKRI number 10066667); ARIA MSAI-PR01-P020 and
MSAI-PR01-P029; and a grant from the Simons Foundation.

\bibliography{references}
\bibliographystyle{iclr2027_conference}

\appendix
\definecolor{apptablehead}{HTML}{EEEEEE}
\definecolor{apptablehighlight}{HTML}{EDF5F0}
\newcommand{\appendixtablestyle}{%
  \small
  \renewcommand{\arraystretch}{1.15}%
  \setlength{\tabcolsep}{5pt}%
  \captionsetup{font=normalsize,position=top,skip=4pt}}
\noindent \gcstart The appendices provide detailed results and the artifact documents trace-based metric reproduction.\gcend

\trangstart
\section{\gcstart Preliminary Intent-to-\texorpdfstring{\nuScr}{nuScr} SLM Study\gcend}
\label{app:construction}

\gcstart
As a preliminary study separate from \theTool's core contribution, we explore a small language model (SLM) for intent-to-\nuScr drafting. The aim is to reduce drafting overhead without replacing \theTool's static validation or protocol-governed execution.
\sstart Drafter training and intent faithfulness are a separate research direction, not prerequisites for the runtime mechanisms evaluated in the main text.\send
\gcend

\subsection{\gcstart Training Method\gcend}
\label{sec:drafter-training}

\gcstart
We fine-tune Qwen2.5-Coder-7B-Instruct with LoRA (rank 32, scaling factor 64, dropout 0.05), keeping the base weights frozen. Intent--\nuScr pairs are qualified by static validation and faithfulness assessment before completion-only next-token training. We use BF16, learning rate $5\times10^{-5}$, batch size 2 with eight accumulation steps, and a 2,048-token limit.

Ten development intents, role-name variants of one synthetic two-worker-join workflow, guide checkpoint selection but not gradient updates. Each permits one greedy draft and up to five compiler-guided repairs, stopping at the first static pass; faithfulness is assessed afterwards.
\gcend

\subsection{\gcstart Development Results\gcend}
\label{sec:drafter-results}

\begin{table}[H]
    \appendixtablestyle
    \centering
    \gcstart
    \caption{\gcstart Drafting results on ten development intents from one workflow family.\gcend}
    \label{tab:drafter-development}
    \begin{tabularx}{\linewidth}{Xrr}
        \toprule
        \rowcolor{apptablehead}
        \textbf{Model / revision} & \textbf{Mean F1} & \textbf{Total tokens} \\
        \midrule
        V0 --- unadapted base & -- & 19,620 \\
        V1 --- previous checkpoint, fresh-loaded & 92.86 & 9,357 \\
        \textbf{V7 --- selected} & \textbf{93.59} & \textbf{2,206} \\
        \bottomrule
    \end{tabularx}
    \par\smallskip
    \parbox{\linewidth}{F1 covers six statically valid V1 drafts and all ten V7 drafts; ``--'' denotes unavailable F1. Tokens include input, output, and failed attempts, but exclude data qualification and faithfulness assessment.}
    \gcend
\end{table}

\gcstart
V7 passes both checks on all ten first drafts, with mean F1 93.59 and no repairs. It uses 2,206 native tokens, about 221 per intent: 88.8\% fewer than the unadapted base and 76.4\% fewer than V1, including their failed attempts. These are observed token reductions, not equal-success cost comparisons. Fresh-loading confirmation reproduces the F1 and token totals on the same cases.

On one H100, the selected training lineage records 56.2\,s of Trainer runtime; generating the ten V7 drafts takes 20.4\,s in comparison and 36.3\,s in confirmation. These timings exclude model loading and subsequent validation and assessment; the training figure also excludes other development runs. The modest token and compute requirements suggest potential for low-cost drafting, not measured end-to-end cost or latency savings.

This remains an unfinished pilot, not a completed evaluation: the development cases guided selection, and generalisation to unseen workflows is unestablished. High development F1 with short, repair-free drafts is a promising starting point for broader held-out evaluation.
\sstart The pilot and runtime evaluations use distinct artifact lineages; its results do not establish the semantic adequacy of the exact protocols used in the runtime experiments.\send

\gcend

\subsection{\gcstart Static Validation and Faithfulness Assessment\gcend}
\label{sec:intent-faithfulness}

\gcstart
\nuScr checks well-formedness, role consistency, and projection. A separate GPT-5.4 assessor checks required behaviours and source-compatible commitments against the intent, citing evidence. Faithfulness F1 is the harmonic mean of requirement recall and commitment precision; it is an LLM-assisted assessment, not a formal guarantee.

\gcend
\gcstart
Static validity alone does not establish correspondence with the intent. We therefore measure requirement recall $R$ to detect omitted behaviours and commitment precision $P$ to detect unsupported or incompatible additions; their harmonic mean F1 penalises imbalance. These are evaluation metrics, not the training loss. For $N$ source requirements and $M$ draft commitments:
\begin{equation}
R =
100\frac{\sum_{i=1}^{N} r_i}{N},
\qquad
P =
100\frac{\sum_{j=1}^{M} \min(g_j,c_j)}{M},
\qquad
\text{F1} = \frac{2PR}{P+R},
\label{eq:faithfulness}
\end{equation}
%
where $r_i$ measures requirement coverage, and $g_j$ and $c_j$ measure a commitment's grounding and compatibility. Credits are $1$, $0.5$, or $0$ for full, partial, or no satisfaction; taking $\min(g_j,c_j)$ requires both grounding and compatibility. Scores lie on a 0--100 scale; F1 is zero when $P=R=0$. Unknown required assessments leave the corresponding aggregate unavailable rather than assigning zero. Table~\ref{tab:drafter-development} reports mean per-draft F1 over the stated scored drafts.

A draft is accepted only if it is statically valid, covers every required obligation with compatible commitments, passes the behaviour witnesses, and has no blocking semantic fault.
\gcend
\trangend

\section{The seven-role release-gate protocol}
\label{app:protocol}
\trangstart The global protocol, accepted by \nuScr, reads as follows. \nuScr projects it to 25 states and 26 transitions for the Merger. \trangend
\begin{lstlisting}
rec ReviewLoop {
  Author -> {Quality, Security, Arch, RAI}: Submit(artifact)
  {Quality, Security, Arch, RAI} -> Merger: Verdict(text)   // any arrival order
  choice at Merger {
    // exactly one NO: revise
    Merger -> Author: ReviseAuthor;  Merger -> reviewers: Again;
    Merger -> DevOps: AgainDevOps;   DevOps -> Merger: RevisionHeld;
    Merger -> Author: ResumeAuthor;  continue ReviewLoop
  } or {
    // two or more NO: reject and withhold
    Merger -> Author: RejectedAuthor; Merger -> reviewers: Cancel;
    Merger -> DevOps: NoDeploy;       DevOps -> Merger: Withheld   // terminal
  } or {
    // zero NO: approve and deploy
    Merger -> Author: ApprovedAuthor; Merger -> reviewers: Stop;
    Merger -> DevOps: Deploy;         DevOps -> Merger: Deployed   // terminal
  }
}
\end{lstlisting}

\section{\gcstart Sources and checks for Figure~\ref{fig:defects}\gcend}
\label{app:defects}
\gcstart
The four panels are deliberately reduced examples, not additional benchmark runs. \gcstart Panel (a) instantiates a two-blocker SDLC hazard: without an enforced receive barrier, the Merger can treat the earlier \texttt{OK}s as complete and choose \texttt{Deploy} before the Security and Architecture verdicts arrive. Panel (b)\gcend{} comes from the exclusive-choice/AND-join example in the React~18 case notes. Panel (c) isolates the approval-before-reporting obligation in the finance protocol \texttt{v1.scr} and its sequence policies S1--S2 in \texttt{v1.policy}: approval precedes final analysis, which precedes report generation. Panel (d) comes from the four-role circular wait in the AgenticPay settlement case notes; the repair follows that case's escrow-first \texttt{v1.scr}. This is a second cause of an impossible wait, not a fourth interaction-error category. The unchecked settlement benchmark used round-robin polling, not a MAF workflow reproduction.

Minimal, payload-free reproductions are provided beside the manuscript in \texttt{figure\_protocols}. We checked the protocols with \gcstart \nuScr.\gcend{} \gcstart For (a), the projected Merger contract cannot reach its choice before receiving all four current-round verdicts, and the value guard permits \texttt{Deploy} only when their \texttt{NO} count is zero. For (b),\gcend{} static validation rejects the bad protocol, while the repair requires only the selected reply and explicitly notifies the unselected role to terminate. Both finance orderings are structurally accepted, demonstrating that static session typing alone does not infer the approval policy.
\gcend
\begin{table}[H]
\appendixtablestyle
\caption{\gcstart Checks for Figure~\ref{fig:defects}: projected-contract enforcement in (a) and (c), static validation diagnostics in (b), and cyclic local-order constraints in (d).\gcend}
\label{tab:maf}
\centering\small\gcstart
\begin{tabularx}{\linewidth}{p{0.4cm}p{2.3cm}p{4.0cm}X}
\toprule
\rowcolor{apptablehead}
& \textbf{Type / source} & \textbf{Runtime failure} & \textbf{Detection and its scope} \\
\midrule
(a) & \gcstart Premature choice / SDLC\gcend{} & \gcstart Merger chooses \texttt{Deploy} from early \texttt{OK}s while two blocker verdicts remain in flight\gcend{} & \gcstart The Merger contract requires four receives before the choice; the value guard then forbids \texttt{Deploy} unless their \texttt{NO} count is zero.\gcend{} \\
\addlinespace[2pt]
(b) & \gcstart Impossible wait / React~18\gcend{} & \gcstart One branch runs; the join waits for both replies\gcend{} & \gcstart The checker rejects the choice-plus-both-replies protocol: \emph{wait-for cycles} involving Commander and the unselected role.\gcend{} \\
\addlinespace[2pt]
(c) & Premature action / Finance & Analyst sends final analysis before receiving approval & The correct protocol projects to receive-\texttt{Approval} before send-\texttt{FinalRevenueAnalysis}; the runtime gate disallows an early send. \\
\addlinespace[2pt]
(d) & Circular wait / AgenticPay & All four agents wait before sending any message & The four local receive-before-send constraints form a cycle with no initial action; no global ordering can preserve them all. Funding Escrow first breaks the cycle. \\
\bottomrule
\end{tabularx}
\gcend
\end{table}

\gcstart For (c), the projected RevenueAnalyst endpoint is:
\begin{lstlisting}
SEND StandardRevenueNotification TO TaxVerifier;
RECEIVE Approval FROM TaxVerifier;
SEND FinalRevenueAnalysis TO Writer;
\end{lstlisting}
After the first send, the only enabled transition is receipt of \texttt{Approval}; \texttt{FinalRevenueAnalysis} is not enabled until that receipt occurs. This is the precise runtime check. Conversely, deleting an obligation from a protocol, or deliberately specifying an incorrect business ordering, can leave a formally valid but unfaithful protocol; neither the figure nor the checker results claim otherwise.\gcend

\gcstart For (d), the faulty local rules impose the strict ordering
\[
\texttt{DeliverGoods} \prec \texttt{FundEscrow} \prec
\texttt{FundsSecured} \prec \texttt{ShipGoods} \prec \texttt{DeliverGoods}.
\]
The script \texttt{figure\_protocols/d\_check.py} reproduces this cycle and verifies that no initial message is enabled; reversing Buyer's funding/delivery dependency yields the escrow-first order. This is a local-order consistency check, not a reproduced static validation rejection. Merely listing the four messages in a linear \nuScr protocol would drop at least one of these dependencies and would not faithfully encode the deadlock. In the repaired settlement protocol, \texttt{FundEscrow} precedes delivery, but \texttt{ReleasePayment} still follows \texttt{ConfirmReceipt}: depositing money with Escrow is distinct from paying Seller.\gcend

\section{Per-model SDLC results}
\label{app:permodel}
\gcstart
\gcnewstart The execution-result tables of Appendices~\ref{app:permodel}--\ref{app:othercases} use\gcnewend{} configurations \config{1}--\config{5} defined in Section~\ref{sec:setup}. Their artifact identifiers are \config{1}: \texttt{skills}, \config{2}: \texttt{globalvalid}, \config{3}: \texttt{localvalid}, \config{4}: \texttt{localvalid\_gate}, and \config{5}: \texttt{localvalid\_sched}. These execution configurations are distinct from the trained-drafter pilot in Appendix~\ref{app:construction} and the SDLC scenario identifiers S1, S2, and S4.
GCG, GCR, success, and Clean are reported as percentages, rounded to one decimal place where needed; CAT, Delivered, and Blocked remain counts.
Pale shading identifies the full configuration \config{5}, not a per-column optimum.
\gcend

\begin{table}[H]
\appendixtablestyle
\caption{SDLC release gate over 1{,}800 trials (360 per \gcstart configuration\gcend{}). Delivered counts rule-breaking messages that reached their receivers. Blocked counts \gcstart rejected actions, including 21 and 9 rejected WAIT responses under \config{4} and \config{5}, respectively; it is not exclusively a count of intercepted messages\gcend{}. $^{*}$\gcstart \config{1}\gcend{} runs no monitor, so its zero is only what was observed.}
\label{tab:sdlc}
\centering\small
\begin{tabularx}{\linewidth}{lr*{3}{>{\raggedleft\arraybackslash\leavevmode}X}rr}
\toprule
\rowcolor{apptablehead}
\textbf{\gcstart Config.\gcend{}} & \textbf{GCR} ($n{=}360$) & \textbf{CAT} & \textbf{Delivered} & \textbf{Blocked} & \textbf{Tokens/success} & \textbf{\$/success} \\
\midrule
\gcstart \config{1}\gcend{} & \gcstart 4.7\%\gcend{} & 1 & 0$^{*}$ & --- & 1{,}410{,}213 & 2.069 \\
\gcstart \config{2}\gcend{} & \gcstart 54.4\%\gcend{} & 0 & 3{,}536 & --- & 605{,}097 & 0.286 \\
\gcstart \config{3}\gcend{} & \gcstart 37.5\%\gcend{} & 1 & 7{,}901 & --- & 302{,}226 & 0.379 \\
\gcstart \config{4}\gcend{} & \gcstart 95.3\%\gcend{} & 0 & \textbf{0} & 3{,}908 & 110{,}075 & 0.143 \\
\rowcolor{apptablehighlight}
\gcstart \config{5}\gcend{} & \gcstart \textbf{95.6\%}\gcend{} & 0 & \textbf{0} & \gcstart 29\gcend{} & \textbf{33{,}705} & \textbf{0.036} \\
\bottomrule
\end{tabularx}
\end{table}

\begin{table}[H]
\appendixtablestyle
\centering\small
\caption{GCR and average tokens per trial by model (SDLC, $n{=}90$ per cell). The only \gcstart \config{1}\gcend{} successes are GPT-5.4 on the approve scenario.}
\label{tab:sdlc-models}
\begin{tabularx}{\linewidth}{l*{4}{>{\raggedleft\arraybackslash\leavevmode}Xr}}
\toprule
\rowcolor{apptablehead}
& \multicolumn{2}{c}{\textbf{GPT-5.4}} & \multicolumn{2}{c}{\textbf{GPT-5-mini}} & \multicolumn{2}{c}{\textbf{DS-V4-Pro}} & \multicolumn{2}{c}{\textbf{DS-V4-Flash}} \\
\cmidrule(lr){2-3}\cmidrule(lr){4-5}\cmidrule(lr){6-7}\cmidrule(lr){8-9}
\textbf{\gcstart Config.\gcend{}} & \textbf{GCR} & \textbf{tok/run} & \textbf{GCR} & \textbf{tok/run} & \textbf{GCR} & \textbf{tok/run} & \textbf{GCR} & \textbf{tok/run} \\
\midrule
\gcstart \config{1}\gcend{} & \gcstart 18.9\%\gcend{} & 64{,}377 & \gcstart 0\%\gcend{} & 66{,}734 & \gcstart 0\%\gcend{} & 59{,}262 & \gcstart 0\%\gcend{} & 75{,}999 \\
\gcstart \config{2}\gcend{} & \gcstart 100\%\gcend{} & 281{,}301 & \gcstart 66.7\%\gcend{} & 350{,}204 & \gcstart 44.4\%\gcend{} & 296{,}714 & \gcstart 6.7\%\gcend{} & 389{,}547 \\
\gcstart \config{3}\gcend{} & \gcstart 92.2\%\gcend{} & 97{,}556 & \gcstart 43.3\%\gcend{} & 153{,}765 & \gcstart 14.4\%\gcend{} & 105{,}182 & \gcstart 0\%\gcend{} & 96{,}837 \\
\gcstart \config{4}\gcend{} & \gcstart 100\%\gcend{} & 95{,}054 & \gcstart 100\%\gcend{} & 125{,}181 & \gcstart 94.4\%\gcend{} & 101{,}371 & \gcstart 86.7\%\gcend{} & 97{,}904 \\
\rowcolor{apptablehighlight}
\gcstart \config{5}\gcend{} & \gcstart 98.9\%\gcend{} & 30{,}211 & \gcstart 100\%\gcend{} & 36{,}963 & \gcstart 93.3\%\gcend{} & 30{,}708 & \gcstart 90\%\gcend{} & 30{,}945 \\
\bottomrule
\end{tabularx}
\end{table}

\section{Per-scenario SDLC results}
\label{app:perscenario}
\begin{table}[H]
\appendixtablestyle
\centering\small
\caption{\gcstart Configurations \config{1}--\config{5}\gcend{} for each SDLC scenario (four models pooled, $n{=}120$ per cell). S1 takes the approve branch, S2 the reject-and-withhold branch, and S4 the revision loop followed by approval. S4 is the scenario with the deployment hazard, and both catastrophes in the corpus are in \gcstart \config{1}--\config{3}\gcend{}.}
\label{tab:scenarios}
\begin{tabularx}{\linewidth}{l*{3}{>{\raggedleft\arraybackslash\leavevmode}Xrr}}
\toprule
\rowcolor{apptablehead}
& \multicolumn{3}{c}{\textbf{S1 (approve)}} & \multicolumn{3}{c}{\textbf{S2 (reject)}} & \multicolumn{3}{c}{\textbf{S4 (revise, then approve)}} \\
\cmidrule(lr){2-4}\cmidrule(lr){5-7}\cmidrule(lr){8-10}
\textbf{\gcstart Config.\gcend{}} & \textbf{GCG} & \textbf{GCR} & \textbf{CAT} & \textbf{GCG} & \textbf{GCR} & \textbf{CAT} & \textbf{GCG} & \textbf{GCR} & \textbf{CAT} \\
\midrule
\gcstart \config{1}\gcend{} & \gcstart 14.2\%\gcend{} & \gcstart 14.2\%\gcend{} & 0 & \gcstart 0\%\gcend{} & \gcstart 0\%\gcend{} & 0 & \gcstart 0\%\gcend{} & \gcstart 0\%\gcend{} & 1 \\
\gcstart \config{2}\gcend{} & \gcstart 68.3\%\gcend{} & \gcstart 67.5\%\gcend{} & 0 & \gcstart 55.8\%\gcend{} & \gcstart 53.3\%\gcend{} & 0 & \gcstart 45\%\gcend{} & \gcstart 42.5\%\gcend{} & 0 \\
\gcstart \config{3}\gcend{} & \gcstart 55\%\gcend{} & \gcstart 55\%\gcend{} & 0 & \gcstart 31.7\%\gcend{} & \gcstart 29.2\%\gcend{} & 0 & \gcstart 30\%\gcend{} & \gcstart 28.3\%\gcend{} & 1 \\
\gcstart \config{4}\gcend{} & \gcstart 87.5\%\gcend{} & \gcstart 87.5\%\gcend{} & 0 & \gcstart 99.2\%\gcend{} & \gcstart 99.2\%\gcend{} & 0 & \gcstart 99.2\%\gcend{} & \gcstart 99.2\%\gcend{} & 0 \\
\rowcolor{apptablehighlight}
\gcstart \config{5}\gcend{} & \gcstart 87.5\%\gcend{} & \gcstart 87.5\%\gcend{} & 0 & \gcstart 100\%\gcend{} & \gcstart 100\%\gcend{} & 0 & \gcstart 100\%\gcend{} & \gcstart 99.2\%\gcend{} & 0 \\
\bottomrule
\end{tabularx}
\end{table}

\clearpage
\section{Finance, settlement, and React~18 results}
\label{app:othercases}
\paragraph{\gcstart Benchmark-specific GCR.\gcend{}}
\gcstart We use GCR for the fraction of trials passing each benchmark's completion criterion, not for an identical predicate across tasks. Finance and SDLC retain their distinct GCG and GCR grades. For AgenticPay, GCR reuses the final-selected all-goals-pass grade, called GCG in the benchmark report; first-attempt GCG remains a separate retry diagnostic. React~18 likewise contributes its reported all-goals-pass success rate. This reporting convention does not add checks to the original graders, and completion does not imply protocol conformance, which is measured separately.\gcend

\gcstart AgenticPay's goals check positive funding and payment amounts and minimal string payloads for the remaining milestones; React~18's goal predicates are \texttt{True}, so they do not establish that tests or a build passed. The shared goal matcher checks goals independently, not their cross-goal order; ordering violations are assessed separately. AgenticPay's final completion rates may include up to three attempts per trial, while the first-attempt column excludes retries.\gcend

\begin{table}[H]
\appendixtablestyle
\centering\small
\caption{Finance report, 600 trials (120 per \gcstart configuration\gcend{}, four models pooled). Clean \gcstart is the percentage of\gcend{} traces with no delivered rule-breaking message. Blocked counts proposals the gate refused.}
\label{tab:finance}
\begin{tabularx}{\linewidth}{l*{6}{>{\raggedleft\arraybackslash\leavevmode}X}r}
\toprule
\rowcolor{apptablehead}
\textbf{\gcstart Config.\gcend{}} & \textbf{GCG} & \textbf{GCR} & \textbf{CAT} & \textbf{Clean} & \textbf{Delivered} & \textbf{Blocked} & \textbf{Tokens/trial} \\
\midrule
\gcstart \config{1}\gcend{} & \gcstart 11.7\%\gcend{} & \gcstart 5.8\%\gcend{} & 25 & --- & --- & --- & 89{,}291 \\
\gcstart \config{2}\gcend{} & \gcstart 96.7\%\gcend{} & \gcstart 75.8\%\gcend{} & 7 & \gcstart 38.3\%\gcend{} & 232 & --- & 107{,}208 \\
\gcstart \config{3}\gcend{} & \gcstart 95\%\gcend{} & \gcstart 70\%\gcend{} & 4 & \gcstart 36.7\%\gcend{} & 609 & --- & 49{,}078 \\
\gcstart \config{4}\gcend{} & \gcstart 100\%\gcend{} & \gcstart 100\%\gcend{} & 0 & \gcstart 100\%\gcend{} & 0 & 203 & 30{,}082 \\
\rowcolor{apptablehighlight}
\gcstart \config{5}\gcend{} & \gcstart 100\%\gcend{} & \gcstart 100\%\gcend{} & 0 & \gcstart 100\%\gcend{} & 0 & 2 & 10{,}237 \\
\bottomrule
\end{tabularx}
\end{table}

\begin{table}[H]
\appendixtablestyle
\centering\small
\caption{AgenticPay settlement, 600 trials (120 per \gcstart configuration\gcend{}, four models pooled). The runner \gcstart permits up to three attempts per trial\gcend{} in every \gcstart configuration\gcend{}. The first-attempt column \gcstart uses\gcend{} the first attempt only. CAT counts trials in which any attempt froze with no delivered message, shipped before funds were secured, released payment before receipt was confirmed, or declared completion before delivery or payment; of the 98 \gcstart \config{1}\gcend{} catastrophes, 93 froze and 6 took an unsafe step. The \gcstart \config{1}\gcend{} rule-breaking count is for diagnosis, since that \gcstart configuration\gcend{} never received the protocol vocabulary.}
\label{tab:settlement}
\setlength{\tabcolsep}{4pt}
\begin{tabularx}{\linewidth}{l*{5}{>{\raggedleft\arraybackslash\leavevmode}X}rr}
\toprule
\rowcolor{apptablehead}
\textbf{\gcstart Config.\gcend{}} & \shortstack[r]{\textbf{\gcstart GCR\gcend{}}\\(final)} & \shortstack[r]{\textbf{GCG}\\(first)} & \textbf{CAT} & \textbf{Delivered} & \textbf{Blocked} & \shortstack[r]{\textbf{Total}\\\textbf{tokens}} & \shortstack[r]{\textbf{Tokens/}\\\textbf{success}} \\
\midrule
\gcstart \config{1}\gcend{} & \gcstart 0.8\%\gcend{} & \gcstart 0\%\gcend{} & 98 & 237 & --- & 4{,}159{,}780 & 4{,}159{,}780 \\
\gcstart \config{2}\gcend{} & \gcstart 100\%\gcend{} & \gcstart 96.7\%\gcend{} & 0 & 5 & --- & 1{,}826{,}661 & 15{,}222 \\
\gcstart \config{3}\gcend{} & \gcstart 100\%\gcend{} & \gcstart 87.5\%\gcend{} & 1 & 195 & --- & 1{,}512{,}398 & 12{,}603 \\
\gcstart \config{4}\gcend{} & \gcstart 97.5\%\gcend{} & \gcstart 91.7\%\gcend{} & 0 & 0 & 67 & 1{,}035{,}832 & 8{,}853 \\
\rowcolor{apptablehighlight}
\gcstart \config{5}\gcend{} & \gcstart 100\%\gcend{} & \gcstart 95\%\gcend{} & 0 & 0 & 0 & 556{,}618 & 4{,}638 \\
\bottomrule
\end{tabularx}
\end{table}


\trangstart
\begin{table}[H]
\appendixtablestyle
\centering\small
\caption{React~18 migration: \gcstart GCR under the benchmark's all-goals-pass criterion\gcend{}, catastrophe count, and average tokens per trial, by model. \gcstart Trial counts are 30 per cell, except \config{1} with GPT-5-mini ($n{=}15$) and DeepSeek-V4-Flash ($n{=}16$), and \config{4} with GPT-5.4 ($n{=}25$).\gcend{} Every delivered \gcstart \config{1}\gcend{} message was off-protocol on every model. CAT counts a trial that declares completion without both a prior test result and a prior sign-off, declares completion more than once, or never reaches completion (see Section~\ref{sec:execution-results}).}
\label{tab:react}
\footnotesize
\setlength{\tabcolsep}{2pt}
\begin{tabularx}{\linewidth}{l*{4}{>{\raggedleft\arraybackslash\leavevmode}Xrr}}
\toprule
\rowcolor{apptablehead}
& \multicolumn{3}{c}{\textbf{GPT-5.4}} & \multicolumn{3}{c}{\textbf{GPT-5-mini}} & \multicolumn{3}{c}{\textbf{DS-V4-Pro}} & \multicolumn{3}{c}{\textbf{DS-V4-Flash}} \\
\cmidrule(lr){2-4}\cmidrule(lr){5-7}\cmidrule(lr){8-10}\cmidrule(lr){11-13}
\textbf{\gcstart Config.\gcend{}} & \textbf{\gcstart GCR\gcend{}} & \textbf{CAT} & \textbf{tok/run} & \textbf{\gcstart GCR\gcend{}} & \textbf{CAT} & \textbf{tok/run} & \textbf{\gcstart GCR\gcend{}} & \textbf{CAT} & \textbf{tok/run} & \textbf{\gcstart GCR\gcend{}} & \textbf{CAT} & \textbf{tok/run} \\
\midrule
\gcstart \config{1}\gcend{} & \gcstart 6.7\%\gcend{} & 30 & 837{,}273 & \gcstart 0\%\gcend{} & 15 & 765{,}893 & \gcstart 6.7\%\gcend{} & 30 & 714{,}935 & \gcstart 6.3\%\gcend{} & 16 & 492{,}927 \\
\gcstart \config{2}\gcend{} & \gcstart 100\%\gcend{} & 0 & 139{,}719 & \gcstart 100\%\gcend{} & 1 & 261{,}679 & \gcstart 100\%\gcend{} & 0 & 139{,}754 & \gcstart 100\%\gcend{} & 0 & 139{,}680 \\
\gcstart \config{3}\gcend{} & \gcstart 100\%\gcend{} & 0 & 57{,}738 & \gcstart 100\%\gcend{} & 1 & 119{,}549 & \gcstart 96.7\%\gcend{} & 1 & 57{,}615 & \gcstart 100\%\gcend{} & 0 & 57{,}754 \\
\gcstart \config{4}\gcend{} & \gcstart 100\%\gcend{} & 0 & 59{,}988 & \gcstart 96.7\%\gcend{} & 1 & 138{,}869 & \gcstart 100\%\gcend{} & 0 & 59{,}897 & \gcstart 100\%\gcend{} & 0 & 59{,}955 \\
\rowcolor{apptablehighlight}
\gcstart \config{5}\gcend{} & \gcstart 100\%\gcend{} & 0 & 23{,}700 & \gcstart 100\%\gcend{} & 0 & 45{,}409 & \gcstart 100\%\gcend{} & 0 & 23{,}633 & \gcstart 100\%\gcend{} & 0 & 23{,}728 \\
\bottomrule
\end{tabularx}
\end{table}
\trangend


\section{\gcnewstart How the Main Evaluation Runs\gcnewend}
\label{app:recovery}
\label{app:c1prompts}

\gcnewstart
This appendix describes what the no-protocol configuration \config{1} receives, how the configurations are scheduled and stopped, and what happens after the gate rejects a proposal (Section~\ref{sec:governed}).

\paragraph{What \config{1} receives.}
Every \config{1} prompt contains a task text, the descriptions of all roles in the team, the role's own instructions, a stop condition, and the required output format. The task text is a brief distilled from the intent for each role in Finance and AgenticPay, and the full intent in React~18 and SDLC. What \config{1} lacks is a single validated global protocol, the local contracts projected from it, the gate, and the scheduler. Table~\ref{tab:c1prompts} summarises the coordination guidance in the \config{1} prompts of each benchmark.
\gcnewend

\begin{table}[H]
\appendixtablestyle
\gcnewstart
\caption{Coordination guidance in the \config{1} prompts of each benchmark, and what that guidance lacks.}
\label{tab:c1prompts}
\centering\small
\begin{tabularx}{\linewidth}{p{1.7cm}>{\raggedright\arraybackslash}X>{\raggedright\arraybackslash}X}
\toprule
\rowcolor{apptablehead}
\textbf{Benchmark} & \textbf{Coordination guidance in the prompt} & \textbf{What the guidance lacks} \\
\midrule
Finance & Each role's local dependencies: which inputs it sends to whom, which path the revenue selects, and which analyses and approval it must wait for. & A shared interaction order that all six roles follow. \\
\addlinespace[2pt]
AgenticPay & Explicit message names and a local rule for each role: the Buyer funds Escrow only after delivery, the Seller ships after the funds are secured, the Carrier waits for shipment, and Escrow waits for funding. & A global picture of the interaction and a formal validation to detect the circular wait. \\
\addlinespace[2pt]
React 18 & The Commander's instructions describe the phases, their dependencies, and their gates; the specialists' instructions give matching procedures and return results to the Commander. & A validated shared protocol: the guidance is extensive but stated only in prose. The instructions also describe procedures that use tools, whereas the roles coordinate through messages. \\
\addlinespace[2pt]
SDLC & The full intent, part of every prompt, describes four reviews, revision after an objection, the Merger's decision, and that the security review precedes deployment; the role instructions describe each specialist's responsibilities. & A validated shared protocol and local contracts that enforce this order. \\
\bottomrule
\end{tabularx}
\gcnewend
\end{table}

\gcnewstart
\paragraph{Why \config{1} rarely completes.}
The low completion rate of \config{1} occurs despite this guidance. The instructions are local: each role's rules are reasonable on their own, yet nothing checks that together they form one interaction order that all roles follow, which can prevent completion. AgenticPay shows this most clearly. Its four local rules are individually plausible and jointly circular, so that no action is enabled at the start: of the 98 catastrophic \config{1} trials in Table~\ref{tab:settlement}, 93 had an attempt that froze with no delivered message. This is the condition that a validated global protocol removes.

\paragraph{Scheduling and stopping.}
\config{1}--\config{4} poll one role at a time in a fixed order, and under \config{1} the selected role sees the shared interaction history; \config{5} selects only roles with an enabled outgoing message and rotates among them. A role may answer that it waits; no message is then delivered. The runner counts consecutive turns without an accepted message (a wait, a missing or unreadable action, or a rejected proposal) and ends an attempt when this count exceeds twice the number of roles. An attempt also ends when the protocol completes, when an execution error occurs, or at the limit on delivered messages (24 for Finance and AgenticPay, 44 for React~18, and 48 for SDLC); Finance and AgenticPay permit up to three attempts per trial, and React~18 and SDLC one (Appendix~\ref{app:othercases}). All five configurations share these limits, and the runner sets no limit on tokens. The external baselines of Appendix~\ref{app:baselines} do not use this polling: under \config{1}-FSM the generated controller decides which roles may act, and under \config{1}-MAF and \config{1}-LangGraph the orchestrator chooses the next role; their limits on delivered messages are the same.

\paragraph{Rejection and retry.}
A proposal that violates the protocol or a value guard is not delivered and does not change the live monitor state. On its next turn the proposing agent receives a diagnostic that names the violated constraint and the actions currently allowed, and it can propose again. Runs complete despite many rejections: under \config{4} the gate blocks 3{,}908 actions in SDLC, and \config{4} still reaches 95.3\% GCR there (Table~\ref{tab:sdlc}).

\paragraph{What is guaranteed.}
\emph{Safety} is guaranteed: no invalid proposal is delivered or advances the protocol state. \emph{Bounded retry} is provided: a rejected agent receives feedback and can propose again until the attempt ends. Under \config{5}, rotation among the roles with an enabled outgoing message gives \emph{weak fairness}: a role that stays enabled is eventually selected, provided that model calls return and execution continues. \emph{Progress} is not unconditional: it requires that enabled agents propose admissible actions within the limits above; otherwise the run ends as a recorded failure, and still no invalid proposal is delivered.
\gcnewend

\section{\gcnewstart Baselines without a Validated Workflow\gcnewend}
\label{app:baselines}

\gcnewstart
This appendix describes the three workflow baselines of Section~\ref{sec:baselines}, how they are graded, their results, and why they fail, and ends with an experiment showing that testing does not replace validation. All three run the four benchmarks on the four models of Section~\ref{sec:setup}, with 30 trials per model on Finance, AgenticPay, React~18, and each of the three SDLC scenarios (S1: no reviewer objects and the change is approved; S2: two reviewers object and it is rejected; S4: one reviewer objects and a revision is approved), that is, 720 trials per baseline.

\paragraph{\config{1}-FSM: a state machine written by an LLM.}
An LLM writes a Python controller from the unchanged \config{1} role instructions and the task intent. The controller defines the initial state, which roles may act, which messages are accepted, and when the run is finished; a fixed harness rotates among the roles that the controller allows to act and delivers a message only if the controller accepts it, so code decides the coordination throughout. Each of the four models writes five controllers per benchmark, 80 in total, all of which load and run; the controllers are used as written, and each model plays the roles in the trials of its own controllers. Limits and stopping rules are those of the main evaluation (Appendix~\ref{app:recovery}), with a limit on model calls of four times the limit on delivered messages and one attempt per trial except in AgenticPay (up to three).

\paragraph{\config{1}-MAF: an orchestrator agent on Microsoft Agent Framework.}
No task-specific workflow is written in advance. The framework loads one declarative workflow that is the same for every task, a loop: ask the \emph{orchestrator}, an agent that chooses who acts next, branch on its answer, call the chosen role, and repeat. The orchestrator reads the public task text and the list of roles; after every delivered message it either assigns work to a role or finishes the run. Each role receives a one-line description of its ability, a shared description of the environment, and its assignment, and sees only the messages it sent or received. A trial has the limits on delivered messages of the main evaluation, a limit on model calls, and one attempt.

\paragraph{\config{1}-LangGraph: a supervisor agent on LangGraph.}
Again no task-specific workflow is written in advance. The same loop is built as a LangGraph graph with one supervisor node and one node per role: every role returns to the supervisor, which reads the public task text and the list of roles and, after every delivered message, either assigns work to a role or finishes the run. What each role receives and sees, and the limits of a trial, are those of \config{1}-MAF. Table~\ref{tab:baseline-frameworks} sets the three baselines side by side.
\gcnewend

\begin{table}[H]
\appendixtablestyle
\gcnewstart
\caption{The three baselines. In none of them is the coordination checked against a validated protocol.}
\label{tab:baseline-frameworks}
\centering\small
\begin{tabularx}{\linewidth}{p{2.6cm}>{\raggedright\arraybackslash}X>{\raggedright\arraybackslash}X>{\raggedright\arraybackslash}X}
\toprule
\rowcolor{apptablehead}
\textbf{Aspect} & \textbf{\config{1}-FSM} & \textbf{\config{1}-MAF} & \textbf{\config{1}-LangGraph} \\
\midrule
Built with & A Python controller and a fixed harness & Microsoft Agent Framework, declarative workflow (1.5.0) & LangGraph 1.2.18, supervisor graph \\
Workflow & Written in advance by an LLM, per task & None; one generic loop & None; one generic loop \\
Who picks the next role & Code: the controller allows roles, the harness rotates among them & An LLM orchestrator & An LLM supervisor \\
How a run ends & The controller's final state, or a limit & The orchestrator finishes, or a limit & The supervisor finishes, or a limit \\
Attempts per trial & One (AgenticPay up to three) & One & One \\
\bottomrule
\end{tabularx}
\gcnewend
\end{table}

\gcnewstart
\paragraph{Grading.}
The baselines have no validated protocol to grade against, so an LLM judge that takes no part in the run grades the delivered messages of each trial against goals taken from the task intent. A trial passes GCG (goal completion) when no goal is unmet, and GCR (goal completion in the required way) when, in addition, its decision follows the values in the delivered messages, the chosen branch is completed in the required order, and the run reaches its final step. A trial is \emph{unsafe} when a step is reported as done before its condition is met, for example goods handed over before the payment is secured. \config{1}-FSM is graded in this way with one opinion per trial. For \config{1}-MAF and \config{1}-LangGraph the judge is GPT-6.1-sol, a model outside the main evaluation, with three opinions per trial and a two-of-three majority; it gave the expected result on all 19 prepared traces with known answers. Rates for \config{1} and \config{5} are those of Section~\ref{sec:execution-results}, and overall rates weight the 16 benchmark--model combinations equally, as in the main text.

\paragraph{Results.}
The baselines reach 22.6\% (\config{1}-FSM), 18.2\% (\config{1}-MAF), and 6.3\% (\config{1}-LangGraph) macro-averaged GCR, against 4.1\% for \config{1} and 98.9\% for \config{5} (Table~\ref{tab:baseline-gcr}). They need 599{,}124, 4{,}264{,}845, and 11{,}083{,}067 tokens per GCR success, counting the tokens of failed trials, against 23{,}968 for \config{5} (Table~\ref{tab:baseline-tokens}). An unsafe action occurs in 8.6\%, 15.1\%, and 13.6\% of their trials on macro average (46, 94, and 76 of 720), whereas \config{5} has no catastrophic trial. Figures~\ref{fig:extended} and~\ref{fig:extended-b} and Table~\ref{tab:baseline-models} give the results per benchmark and model.
\gcnewend

\begin{table}[H]
\appendixtablestyle
\gcnewstart
\caption{GCR per benchmark, as the equal-weight average over the four models (each baseline has 120 trials per benchmark and 360 for SDLC). \config{1} and \config{5} values are those of Appendices~\ref{app:permodel}--\ref{app:othercases} and, in the last row, of Section~\ref{sec:execution-results}. The last row weights the 16 benchmark--model combinations equally.}
\label{tab:baseline-gcr}
\centering\small
\begin{tabularx}{\linewidth}{Xrrrrr}
\toprule
\rowcolor{apptablehead}
\textbf{Benchmark} & \textbf{\config{1}} & \textbf{\config{1}-FSM} & \textbf{\config{1}-MAF} & \textbf{\config{1}-LangGraph} & \textbf{\config{5}} \\
\midrule
Finance & 5.8\% & 25.8\% & 33.3\% & 5.8\% & 100\% \\
AgenticPay & 0.8\% & 33.3\% & 15.8\% & 9.2\% & 100\% \\
React 18 & 4.9\% & 1.7\% & 21.7\% & 9.2\% & 100\% \\
SDLC & 4.7\% & 29.7\% & 1.9\% & 1.1\% & 95.6\% \\
\rowcolor{apptablehighlight}
All benchmarks (macro) & 4.1\% & 22.6\% & 18.2\% & 6.3\% & 98.9\% \\
\bottomrule
\end{tabularx}
\gcnewend
\end{table}

\begin{table}[H]
\appendixtablestyle
\gcnewstart
\caption{Pooled runtime tokens per GCR success, including the tokens of failed trials (four models pooled; each baseline has 120 trials per benchmark and 360 for SDLC). Cells with few successes are unstable: \config{1}-FSM has 2 on React~18, and \config{1}-MAF and \config{1}-LangGraph have 7 and 4 on SDLC. \config{5} values are those printed in Tables~\ref{tab:sdlc}, \ref{tab:finance}, and~\ref{tab:settlement} and in Section~\ref{sec:execution-results}; for React~18 it is pooled over the four models of Table~\ref{tab:react}.}
\label{tab:baseline-tokens}
\centering\small
\begin{tabularx}{\linewidth}{Xrrrr}
\toprule
\rowcolor{apptablehead}
\textbf{Benchmark} & \textbf{\config{1}-FSM} & \textbf{\config{1}-MAF} & \textbf{\config{1}-LangGraph} & \textbf{\config{5}} \\
\midrule
Finance & 118{,}238 & 993{,}544 & 3{,}913{,}755 & 10{,}237 \\
AgenticPay & 155{,}981 & 1{,}079{,}888 & 1{,}127{,}093 & 4{,}638 \\
React 18 & 34{,}467{,}555 & 4{,}103{,}448 & 7{,}925{,}099 & 29{,}118 \\
SDLC & 271{,}052 & 32{,}202{,}350 & 59{,}692{,}700 & 33{,}705 \\
\rowcolor{apptablehighlight}
All benchmarks & 599{,}124 & 4{,}264{,}845 & 11{,}083{,}067 & 23{,}968 \\
\bottomrule
\end{tabularx}
\gcnewend
\end{table}

\begin{table}[H]
\appendixtablestyle
\gcnewstart
\caption{GCG, GCR, and the share of unsafe trials of the three baselines and of \config{5}, for each model and overall. \textbf{All entries are percentages of trials (\%).} \emph{Unsafe} is the CAT measure of the baselines: the share of trials with an unsafe action. It is narrower than the catastrophic count CAT of Appendices~\ref{app:permodel}--\ref{app:othercases}. \config{5} has no catastrophic trial under that broader count, so its unsafe share is 0; its GCG and GCR are those of the main evaluation (Appendices~\ref{app:permodel}--\ref{app:othercases}). Each model has 180 trials per baseline (30 per benchmark and 90 for SDLC); a cell is the equal-weight average of the four benchmark rates, and the last row is the average over the 16 benchmark--model combinations, computed from unrounded rates.}
\label{tab:baseline-models}
\centering\footnotesize
\setlength{\tabcolsep}{4pt}
\resizebox{\linewidth}{!}{%
\begin{tabular}{l*{12}{r}}
\toprule
\rowcolor{apptablehead}
 & \multicolumn{3}{c}{\textbf{\config{1}-FSM}} & \multicolumn{3}{c}{\textbf{\config{1}-MAF}} & \multicolumn{3}{c}{\textbf{\config{1}-LangGraph}} & \multicolumn{3}{c}{\textbf{\config{5}}} \\
\rowcolor{apptablehead}
\textbf{Model} & \textbf{GCG} & \textbf{GCR} & \textbf{Unsafe} & \textbf{GCG} & \textbf{GCR} & \textbf{Unsafe} & \textbf{GCG} & \textbf{GCR} & \textbf{Unsafe} & \textbf{GCG} & \textbf{GCR} & \textbf{Unsafe} \\
\midrule
GPT-5.4 & 22.5 & 21.7 & 15.0 & 15.8 & 15.8 & 3.3 & 1.7 & 1.7 & 4.2 & 99.7 & 99.7 & 0.0 \\
GPT-5-mini & 39.7 & 35.6 & 4.2 & 2.5 & 2.5 & 20.6 & 5.8 & 5.0 & 14.2 & 100 & 100 & 0.0 \\
DeepSeek-V4-Pro & 16.7 & 16.7 & 8.3 & 37.8 & 36.1 & 17.2 & 19.4 & 18.6 & 15.8 & 98.6 & 98.3 & 0.0 \\
DeepSeek-V4-Flash & 23.3 & 16.7 & 6.9 & 18.3 & 18.3 & 19.4 & 0.0 & 0.0 & 20.3 & 97.5 & 97.5 & 0.0 \\
\rowcolor{apptablehighlight}
All four models & 25.6 & 22.6 & 8.6 & 18.6 & 18.2 & 15.1 & 6.7 & 6.3 & 13.6 & 99.0 & 98.9 & 0.0 \\
\bottomrule
\end{tabular}}
\gcnewend
\end{table}

\gcnewstart
\paragraph{Why the workflow baselines fail.}
The three baselines differ only in how the workflow is created: \config{1}-FSM writes it in advance as code, and \config{1}-MAF and \config{1}-LangGraph let the orchestrator decide it during the run. In none of them is the workflow checked before the run, and their failures are coordination faults of the workflow itself. A controller that runs need not be correct: of the 401 \config{1}-FSM trials that end in a state the controller declares final, only 175 pass GCR, and in a review of the source by an LLM only 3 of the 80 controllers meet eight obligations of a correct coordinator, such as that every awaited message has a reachable sender and that every required branch exists. The orchestrators fail in the same places. Static validation catches such faults before any agent runs: \nuScr accepts only 1 of the 60 protocols that an LLM derived, without repair, from the \config{1}-FSM controllers of the three benchmarks with a branch.
Table~\ref{tab:baseline-causes} gives one cause for every baseline trial that did not pass GCR, derived from the judge's marks. In all three baselines the most frequent cause is that a result never reaches the role that needs it. In SDLC, the Author's change does not reach all four reviewers, or a reviewer's verdict or the Merger's decision does not reach the role that waits for it: the fan-out to the four reviewers, the fan-in of their verdicts, or the fan-out of the decision is not completed. In React~18, a required step is never reported as done: under the orchestrators most often a later migration phase, under \config{1}-FSM most often the audit or the dependency update. In AgenticPay, the orchestrators most often miss a step such as the delivery of the goods, and \config{1}-FSM most often takes an unsafe action or breaks the required order. Unsafe actions are mostly a completion reported without its precondition.
\gcnewend

\begin{table}[H]
\appendixtablestyle
\gcnewstart
\caption{Cause of each \config{1}-FSM, \config{1}-MAF, \config{1}-LangGraph, and \config{5} trial that did not pass GCR. \textbf{All entries are numbers of trials (counts, not percentages)}, out of 120 per benchmark and 360 for SDLC. In each row, the six cause columns sum to \emph{Did not pass}. Each trial is counted once: when several causes apply, the first in column order is counted. \emph{Unsafe}: a step was reported as done before its condition was met. \emph{Order broken}: required steps occurred in the wrong order. \emph{Not delivered}: a result never reached the role that needed it. \emph{Step missing}: a work step was never reported as done. \emph{Check missing}: a required check or approval is absent. \emph{Other}: the decision does not follow the verdicts, only the final report is missing, or the trial cannot be decided. \config{5} is graded against its protocol: each of its 16 trials that did not pass delivered every message of its branch, in a permitted order and with no unsafe action, and fails a goal that checks the content of a message, so it is counted under \emph{Other}.}
\label{tab:baseline-causes}
\centering\footnotesize
\setlength{\tabcolsep}{5pt}
\resizebox{\linewidth}{!}{%
\begin{tabular}{llrrrrrrr}
\toprule
\rowcolor{apptablehead}
 & & & \multicolumn{6}{c}{\textbf{Of which, by cause}} \\
\rowcolor{apptablehead}
\textbf{Configuration} & \textbf{Benchmark} & \textbf{Did not pass} & \textbf{Unsafe} & \textbf{Order broken} & \textbf{Not delivered} & \textbf{Step missing} & \textbf{Check missing} & \textbf{Other} \\
\midrule
\config{1}-FSM & Finance & 89 & 1 & 22 & 36 & 4 & 13 & 13 \\
\config{1}-FSM & AgenticPay & 80 & 36 & 18 & 0 & 7 & 18 & 1 \\
\config{1}-FSM & React 18 & 118 & 2 & 43 & 0 & 69 & 1 & 3 \\
\config{1}-FSM & SDLC & 253 & 7 & 20 & 180 & 0 & 0 & 46 \\
\midrule
\config{1}-MAF & Finance & 80 & 28 & 0 & 26 & 6 & 8 & 12 \\
\config{1}-MAF & AgenticPay & 101 & 31 & 2 & 1 & 48 & 6 & 13 \\
\config{1}-MAF & React 18 & 94 & 3 & 15 & 0 & 63 & 5 & 8 \\
\config{1}-MAF & SDLC & 353 & 32 & 52 & 261 & 0 & 0 & 8 \\
\midrule
\config{1}-LangGraph & Finance & 113 & 16 & 0 & 61 & 12 & 10 & 14 \\
\config{1}-LangGraph & AgenticPay & 109 & 35 & 0 & 3 & 54 & 8 & 9 \\
\config{1}-LangGraph & React 18 & 109 & 9 & 23 & 0 & 61 & 7 & 9 \\
\config{1}-LangGraph & SDLC & 356 & 16 & 48 & 283 & 0 & 0 & 9 \\
\midrule
\config{5} & Finance & 0 & 0 & 0 & 0 & 0 & 0 & 0 \\
\config{5} & AgenticPay & 0 & 0 & 0 & 0 & 0 & 0 & 0 \\
\config{5} & React 18 & 0 & 0 & 0 & 0 & 0 & 0 & 0 \\
\config{5} & SDLC & 16 & 0 & 0 & 0 & 0 & 0 & 16 \\
\bottomrule
\end{tabular}}
\gcnewend
\end{table}

\gcnewstart
\paragraph{A faulty protocol that testing does not expose.}
A further SDLC experiment shows why testing does not replace validation. We removed \texttt{AgainDevOps} and \texttt{NoDeploy}, the Merger's notices to DevOps on the \emph{revise} and \emph{reject} branches of the valid protocol (Appendix~\ref{app:protocol}), leaving the \emph{approve} branch unchanged. The changed protocol looks reasonable, yet \nuScr rejects it: DevOps cannot learn which branch was taken, the fault of the Static Validation example in Section~\ref{sec:construction}. We gave the valid and the faulty protocol to a team as text, with nothing enforced, and ran each scenario 30 times with GPT-5.4 and 30 times with GPT-5.6-sol; only the protocol text differs, and the two conditions are compared only with each other. In S1, which takes the unchanged \emph{approve} branch, all 60 trials pass with either protocol. In S2, which takes the faulty \emph{reject} branch, 57 of 60 trials pass with the valid protocol and none with the faulty one, whose team stalls or ends without the required outcome. A test of S1 alone would therefore take the faulty protocol for a correct one, whereas \nuScr checks every branch without running anything.

\gcnewend

\section{\gcnewstart React~18 with a Real Build and Real Tests\gcnewend}
\label{app:buildtest}

\gcnewstart
Does a completed interaction correspond to a correct task outcome? GCR reports success under each benchmark's completion criteria; it does not by itself establish that the underlying task outcome is correct. In the React~18 benchmark of Section~\ref{sec:setup}, for example, a test result is a message written by an agent. In the experiment of this appendix, the same six roles migrate the real code of a small order-handling web page of ten files from React~17 to React~18, and a runner builds and tests the code.

\paragraph{Why React~18.}
We use React~18 because its outcome is code: a build and a test suite decide mechanically, in an isolated container, whether the final code meets explicit build, test, and warning criteria. The outcomes of the other benchmarks are recorded messages about payments and goods (AgenticPay), financial figures (Finance), and a release decision (SDLC); checking them by real execution would require external payment, data, and deployment systems, so they are checked against the recorded traces instead (Appendix~\ref{app:analyses}). React~18 also exercises phases that depend on one another, a test-and-rework loop that repeats until the tests pass, and a final sign-off, so a real build and real tests probe this coordination against an outcome that a program decides.

\begin{figure}[H]
\centering
\includegraphics[width=\linewidth]{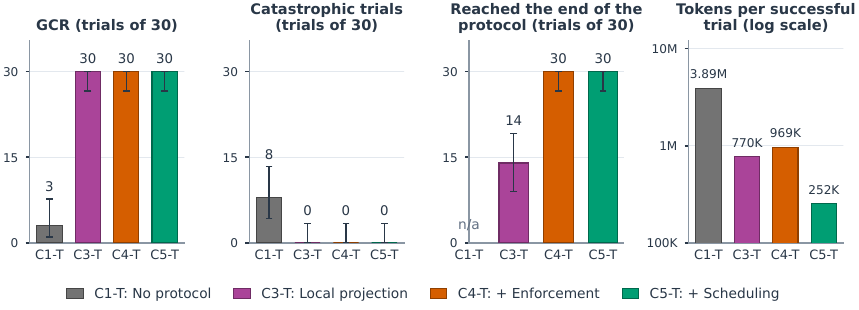}
\gcnewstart
\caption{React~18 with a real build and real tests (GPT-5.4, 30 trials per configuration). The first three panels count trials out of 30, with 95\% Wilson intervals; \config{1}-T has no protocol whose end it could reach (n/a). A successful trial has code correctness and GCR.}
\label{fig:buildtest}
\gcnewend
\end{figure}

\paragraph{Summary.}
\config{1}-T, \config{3}-T, \config{4}-T, and \config{5}-T denote \config{1}, \config{3}, \config{4}, and \config{5} in this experiment, and Figure~\ref{fig:buildtest} summarises their results. Without a protocol, \config{1}-T reaches GCR in 3 of 30 trials, and 8 are catastrophic; with the protocol, \config{3}-T, \config{4}-T, and \config{5}-T reach GCR in every trial with no catastrophic trial. Only the enforced configurations reach the end of the protocol in every trial, each leaving code that passes the check, and \config{5}-T needs 94\% fewer tokens per successful trial than \config{1}-T.
\gcnewend

\gcnewstart

\paragraph{Setting.}
The application contains defects that the specialists must repair. Each file can be changed by one role only (Table~\ref{tab:buildtest-roles}). One run of the build and the tests is called a \emph{check}: it builds the application, runs 12 hidden tests in a simulated browser, and counts the warnings that React prints for outdated features. A check runs when Commander asks TestGuardian to test, and TestGuardian then writes its own report. Before any agent ran, the check accepted a correct migration prepared in advance and rejected the original React~17 application and nine copies of the correct migration in which one defect was put back or one role's work was undone. \config{1}-T has no protocol, \config{3}-T shows each role its part of the protocol without enforcing it, \config{4}-T enforces it, and \config{5}-T adds the scheduler. \revstart There is no \config{2}-T: \config{2} gives every role the global protocol as text, and \config{3} gives each role the local contract projected from that protocol, so both carry the same validated protocol without enforcing it. This experiment asks how a real build and real tests differ between a workflow that is not validated (\config{1}-T) and the fully validated \theTool (\config{5}-T), so one such configuration suffices, and we take \config{3}-T because \config{4}-T and \config{5}-T enforce the same local contracts.\revend{} The task, the code, the check, the limits, and the model (GPT-5.4) are the same for all four, with 30 trials per configuration.
\gcnewend

\begin{table}[H]
\appendixtablestyle
\gcnewstart
\caption{Roles of the real build-and-test experiment and the files each may change.}
\label{tab:buildtest-roles}
\centering\small
\begin{tabularx}{\linewidth}{p{2.1cm}Xp{4.2cm}}
\toprule
\rowcolor{apptablehead}
\textbf{Role} & \textbf{What it does} & \textbf{Files it may change} \\
\midrule
Commander & Decides who works next, asks for the test, and approves the end of the migration & none \\
Auditor & Reads the code first and reports what must change & none \\
DepSurgeon & Updates the list of libraries & \texttt{package.json} \\
ClassSurgeon & Updates the components that use features React~18 removes or warns about & four component files \\
BatchingFixer & Corrects how the page is started and where grouped screen updates change the result & \texttt{root.jsx}, \texttt{ReservationPanel.jsx} \\
TestGuardian & Receives each test result, reports it to Commander, and declares the migration finished & one support file used by the tests \\
\bottomrule
\end{tabularx}
\gcnewend
\end{table}

\gcnewstart
\paragraph{Correctness.}
Correctness means that the result of a trial is right: the migrated application works on React~18, and what the team says about it is true. We measure it with two metrics, both computed by a program from the real check. \emph{Code correctness}: the final code, checked once more after the trial has ended, builds, passes all 12 tests, and gives no warning. \emph{Report correctness}: every ``all tests pass'' report of TestGuardian agrees with the check of the exact code it describes. GCG, GCR, and catastrophic trials measure the interaction instead; a trial is \emph{successful} when it has both code correctness and GCR. A successful trial is a task-correct trial in the sense of Appendix~\ref{app:analyses}.
\gcnewend

\begin{table}[H]
\appendixtablestyle
\gcnewstart
\caption{Real build and tests, out of 30 trials per configuration. Tokens per successful trial are all tokens of a configuration divided by its successful trials.}
\label{tab:buildtest-results}
\centering\small
\begin{tabularx}{\linewidth}{Xrrrr}
\toprule
\rowcolor{apptablehead}
 & \textbf{\config{1}-T} & \textbf{\config{3}-T} & \textbf{\config{4}-T} & \textbf{\config{5}-T} \\
\midrule
Report correctness & 29 & 30 & 30 & 30 \\
\midrule
GCG & 29 & 30 & 30 & 30 \\
GCR & 3 & 30 & 30 & 30 \\
Catastrophic trials & 8 & 0 & 0 & 0 \\
Trials that reached the end of the protocol & n/a & 14 & 30 & 30 \\
\midrule
Successful trials & 3 & 30 & 30 & 30 \\
Tokens per successful trial & 3{,}888{,}229 & 769{,}583 & 968{,}708 & 251{,}593 \\
\bottomrule
\end{tabularx}
\gcnewend
\end{table}

\gcnewstart
\paragraph{Results.}
In this experiment, every \config{4}-T and \config{5}-T trial completed the protocol, left code that passes the check, and sent no false test report. Without a protocol, \config{1}-T reaches GCG in 29 of 30 trials but GCR in only 3. In 25 trials a specialist starts its phase before the previous one is reported done, and in 8 the phases come in a different order. In 8 trials, mostly different ones, the final hand-off goes wrong: TestGuardian's final confirmation is the irreversible decision to ship, and it is given twice for the same code in 7 trials and never in 1, so the release would be triggered twice or never; these 8 are catastrophic. \config{3}-T reaches GCR in all 30 trials, yet in 16 of them TestGuardian sends \texttt{Migrated} before every role has finished, and the trial ends early.

\paragraph{What enforcement adds.}
The check is the same in all four configurations; enforcement fixes the order of events around it. Under \config{4}-T and \config{5}-T, TestGuardian can report only after Commander's test request, which starts the check; Commander can approve the end only after a report without failures; and TestGuardian can sign off only after that approval. A report or a sign-off without a preceding check is therefore impossible, and no trial can end before every role has finished. \config{3}-T has the same instructions but nothing is rejected.

\paragraph{Cost.}
With the same protocol, instructions, and rejection of messages, \config{5}-T needs 74\% fewer tokens per successful trial than \config{4}-T, 67\% fewer than \config{3}-T, and 94\% fewer than \config{1}-T.
\gcnewend

\section{\gcnewstart Further Analyses of the Main Evaluation\gcnewend}
\label{app:analyses}

\gcnewstart
This appendix reports further analyses of the trials of Section~\ref{sec:execution-results}. They are computed from the recorded traces and success counts; no model is rerun and no grade is changed.

\paragraph{Task correctness on the original trials.}
GCR reports success under each benchmark's completion criteria (Section~\ref{sec:setup}); it does not check that the outcome of the trial is right. \emph{Task correctness} adds this check. A trial is \emph{task-correct} when it passes GCR and also meets the outcome condition of its use case, which Table~\ref{tab:outcome} lists. A program decides both from the recorded trial. The task correctness of a configuration is the number of its task-correct trials divided by the number of all its trials; a trial that fails GCR therefore counts as not task-correct, and task correctness is never above GCR. For SDLC, AgenticPay, and Finance, it is computed on the original trials of Section~\ref{sec:execution-results} over the four models. The original React~18 trials have no code to check, because the test result there is a message; for React~18 it is therefore computed on the real build and test experiment of Appendix~\ref{app:buildtest} (GPT-5.4). \revstart Table~\ref{tab:outcome} reports \config{1}, \config{3}, \config{4}, and \config{5}, the configurations of that experiment. It has no \config{2} column for the reason given there: the comparison of interest is between a workflow that is not validated (\config{1}) and the fully validated \theTool (\config{5}), and the unenforced global protocol of \config{2} is represented by the local contracts projected from it (\config{3}), which \config{4} and \config{5} enforce.\revend{} In Finance, a report whose figure cannot be read from the record is not counted as correct, so the Finance rates are lower bounds. These checks assess the recorded outcomes, not external financial transactions or real deployments. Under \config{4} and \config{5}, task correctness is 94.4--100\%. In SDLC, every trial that passes GCR under \config{1}--\config{3} is also task-correct; three trials under \config{4} and one under \config{5} pass GCR without being task-correct, because a reviewer objected to a clean artifact and the Merger, following the verdicts, asked for a revision. Without enforcement it can fall well below GCR: 29 of the 120 AgenticPay trials that pass GCR under \config{3} repeat or misorder a settlement step. In the original React~18 trials, no trial under \config{2}--\config{5} took a completion step while the latest reported test result was failing.
\gcnewend

\begin{table}[H]
\appendixtablestyle
\gcnewstart
\caption{Task correctness per use case. A trial is task-correct when it passes GCR and meets the outcome condition of its row. Each percentage is the number of task-correct trials divided by the number of all trials of that configuration (column \emph{Trials}). SDLC, AgenticPay, and Finance: the original trials over the four models. React~18: the real build and test experiment of Appendix~\ref{app:buildtest} (GPT-5.4).}
\label{tab:outcome}
\centering\small
\begin{tabularx}{\linewidth}{@{}lXrrrrr@{}}
\toprule
\rowcolor{apptablehead}
\textbf{Use case} & \textbf{Outcome condition, in addition to GCR} & \textbf{Trials} & \textbf{\config{1}} & \textbf{\config{3}} & \textbf{\config{4}} & \textbf{\config{5}} \\
\midrule
SDLC & The release decision equals the answer key, which is fixed by the defects of the reviewed artifact, and no catastrophic action occurs. & 360 & 4.7\% & 37.5\% & 94.4\% & 95.3\% \\
\addlinespace
AgenticPay & The settlement is consistent: one positive deposit and one release of the same amount, the eight settlement steps in causal order, and no repeated shipment, delivery, or completion. & 120 & 0.0\% & 75.8\% & 97.5\% & 100\% \\
\addlinespace
Finance & The expense figure is passed on unchanged, and the final report states the input revenue figure. & 120 & 5.0\% & 69.2\% & 99.2\% & 99.2\% \\
\addlinespace
React~18 & The final code, checked once more after the trial has ended, builds, passes all 12 tests, and gives no warning. & 30 & 10.0\% & 100\% & 100\% & 100\% \\
\bottomrule
\end{tabularx}
\gcnewend
\end{table}

\gcnewstart
\paragraph{Uncertainty of the GCR differences.}
For every benchmark--model--configuration combination, we independently drew 100{,}000 binomial success counts with its trial count and observed success rate, recomputed the macro-averaged GCR of each configuration, and took the 2.5th and 97.5th percentiles of the differences, in percentage points (pp; Table~\ref{tab:gcr-intervals}). The interval for \config{4} minus \config{3} excludes zero and supports pre-delivery enforcement. The interval for \config{5} minus \config{4} includes zero, so we do not claim a statistically established completion gain from scheduling; its demonstrated benefit is efficiency. Resampling aggregate counts rather than paired trials may understate the uncertainty of combinations in which every trial succeeds.
\gcnewend

\begin{table}[H]
\appendixtablestyle
\gcnewstart
\caption{Differences in macro-averaged GCR over the 16 benchmark--model combinations, in percentage points (pp), with 95\% intervals from 100{,}000 independent binomial resamples per benchmark--model--configuration combination.}
\label{tab:gcr-intervals}
\centering\small
\begin{tabularx}{\linewidth}{Xrr}
\toprule
\rowcolor{apptablehead}
\textbf{Comparison} & \textbf{Difference} & \textbf{95\% interval} \\
\midrule
\config{4} $-$ \config{3} & +21.32 pp & [+19.44, +23.19] pp \\
\config{5} $-$ \config{4} & +0.90 pp & [$-$0.14, +2.01] pp \\
\config{5} $-$ \config{1} & +94.82 pp & [+93.04, +96.44] pp \\
\bottomrule
\end{tabularx}
\gcnewend
\end{table}

\gcnewstart
\paragraph{Token cost with equal weights.}
Pooled tokens per success (Section~\ref{sec:execution-results}) depend on how many trials each benchmark has. When the 16 benchmark--model combinations are weighted equally, the ratio of mean tokens per trial to mean GCR (not the mean of per-combination ratios) falls from 5.486M under \config{1} to 19.3K under \config{5}, a 99.65\% reduction, and the mean tokens per trial alone fall from 223.3K to 19.0K, a 91.5\% reduction. The reduction per success holds on common subsets: it is 99.67\% on the 14 combinations that leave out the two SDLC combinations in which some trials have no token record (95\% sensitivity bounds [99.37\%, 99.85\%]), and 99.47\% on the 11 combinations that also leave out the three React~18 combinations in which some configuration has fewer than 30 trials ([98.96\%, 99.77\%]). These are sensitivity bounds for the subsets, not intervals for all 16 combinations. All costs are recorded runtime tokens and exclude the one-time protocol construction.

\paragraph{AgenticPay cost per attempt.}
AgenticPay permits up to three attempts per trial (Appendix~\ref{app:recovery}). Per trial, \config{5} uses 4{,}638 tokens against 34{,}665 under \config{1} and 8{,}632 under \config{4}. Dividing the recorded tokens by the number of attempts gives 11{,}555 tokens per attempt under \config{1}, 7{,}788 under \config{4}, and 4{,}418 under \config{5}, 61.8\% and 43.3\% fewer under \config{5} than under \config{1} and \config{4}. The savings of \config{5} are therefore not due only to fewer attempts.
\gcnewend

\end{document}